\documentclass[10pt,twocolumn,letterpaper]{article}

\usepackage[pagenumbers]{cvpr} 

\usepackage{marvosym}

\definecolor{cvprblue}{rgb}{0.21,0.49,0.74}
\usepackage[pagebackref,breaklinks,colorlinks,allcolors=cvprblue]{hyperref}

\def\confName{CVPR}
\def\confYear{2027}

\title{UE-Edit: Engine-Rendered High-Consistency Pairs for Instruction-Based Video Editing}

\author{
Yangyi Cao\textsuperscript{1,*},
Yuanhang Li\textsuperscript{1,*},
Lan Chen\textsuperscript{1},
Yiren Song\textsuperscript{2},
and Qi Mao\textsuperscript{1,\Letter} \\
\textsuperscript{1}School of Information and Communication Engineering,
Communication University of China \\
\textsuperscript{2}Show Lab, National University of Singapore
}

\usepackage{xspace}
\usepackage{color}
\usepackage{multirow}
\usepackage{ifthen}
\usepackage{paralist}

\long\def\ignorethis#1{}

\definecolor{gray}{rgb}{0.35,0.35,0.35}
\definecolor{MyBlue}{rgb}{0,0.2,0.8}
\definecolor{MyRed}{rgb}{0.8,0.2,0}
\definecolor{MyGreen}{rgb}{0.0,0.5,0.1}
\definecolor{MyGray}{rgb}{0.4,0.4,0.4}
\definecolor{purple}{RGB}{112,48,160}

\newlength\paramargin
\newlength\figmargin
\newlength\subfigmargin
\newlength\secmargin
\newlength\subsecmargin
\newlength\tabmargin
\newlength\eqmargin

\usepackage{array}
\newcolumntype{L}[1]{>{\raggedright\let\newline\\\arraybackslash\hspace{0pt}}m{#1}}
\newcolumntype{C}[1]{>{\centering\let\newline\\\arraybackslash\hspace{0pt}}m{#1}}
\newcolumntype{R}[1]{>{\raggedleft\let\newline\\\arraybackslash\hspace{0pt}}m{#1}}

\newcommand{\secref}[1]{Section~\ref{sec:#1}}

\newcommand{\figref}[1]{Fig.~\ref{fig:#1}}
\newcommand{\tabref}[1]{Table~\ref{tab:#1}}

\newcommand{\Paragraph}[1]{\noindent\textbf{#1}}

\usepackage{booktabs}
\usepackage{makecell}
\usepackage{amssymb}
\usepackage{graphicx}
\usepackage[table]{xcolor}

\begin{document}

\twocolumn[{
    \maketitle 
    \begin{center}
        \centering
        \includegraphics[width=\textwidth]{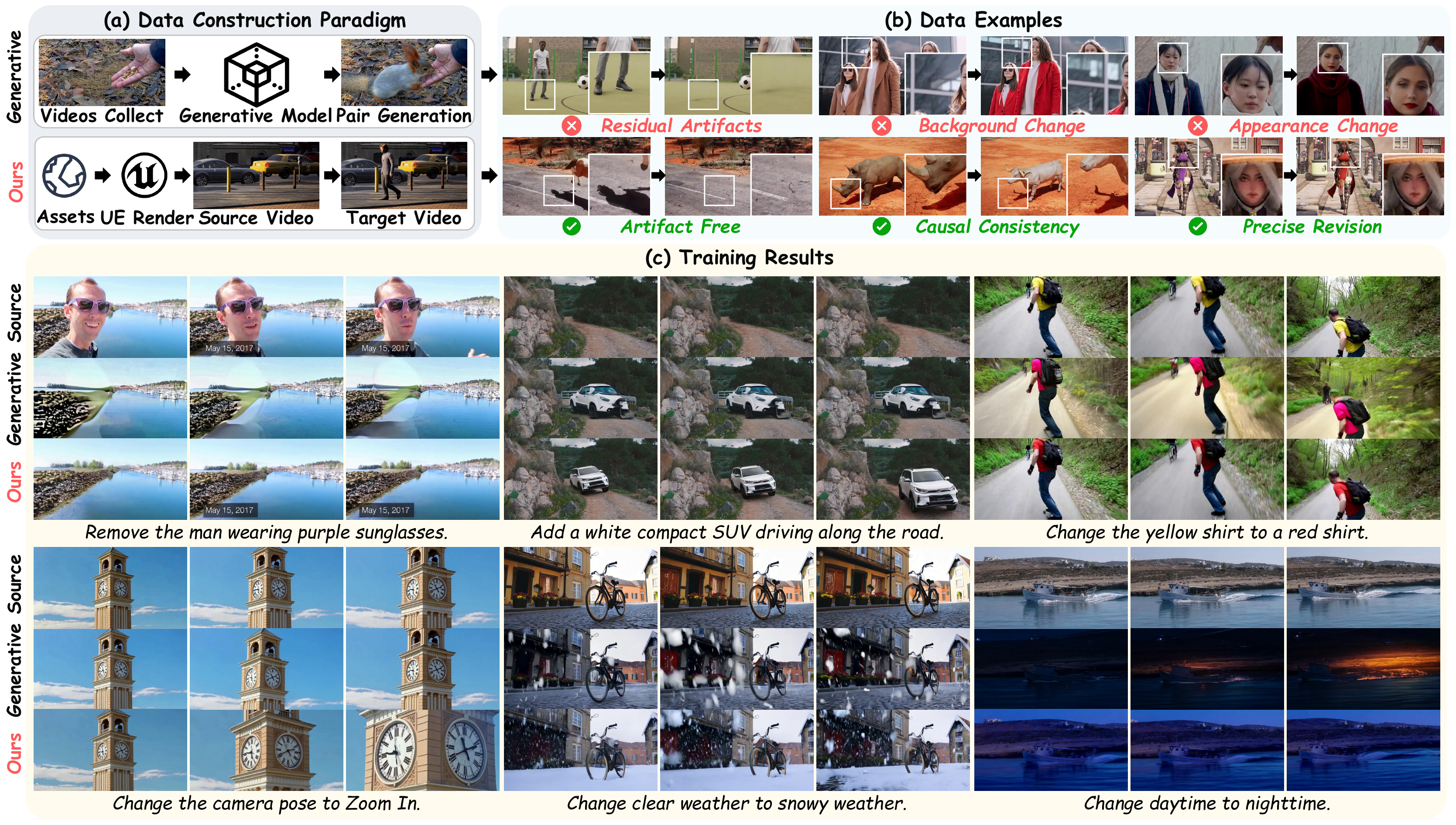} 
        
        \captionof{figure}{
            \textbf{Our UE-based dataset vs. generative-model-based dataset.}
            %
            %
            (a) Generative-model-based construction applies generative video editing models to produce edited counterparts, whereas UE-based construction renders source--target pairs from 3D assets, changing only instructed attributes.
            (b) Compared with generative pairs, UE pairs avoid residual artifacts, unintended background changes, and appearance variations, while maintaining causal consistency and enabling precise edits. 
            (c) Models trained on generative-model-based data inherit its failure modes, whereas those trained on our UE-based data faithfully and precisely execute the requested edits.
        }
        \label{fig:teaser}
    \end{center}
}]

\begingroup
\renewcommand{\thefootnote}{}
\footnotetext{\textsuperscript{*}  Equal contribution. \textsuperscript{\Letter} Corresponding author.}
\endgroup

\begin{abstract}
Training-based instruction-guided video editing relies on paired supervision to learn the desired transformations while preserving unrelated content. 
However, existing data construction pipelines based on generative models may introduce unintended changes and limit the range of supported editing operations. 
To address these limitations, we introduce \textbf{UE-Edit}, a controllable data construction pipeline based on Unreal Engine. 
By explicitly modifying only the attributes targeted by each instruction while keeping other configurations unchanged, UE-Edit produces editing pairs with accurate visual correspondence and consistent non-target content. 
%
Its automated pipeline further enables scalable construction of \textbf{UE-Edit-410K}, comprising \textbf{410,445} triplets of source, instructions, and target videos across $41$ UE scenes and $42$ fine-grained editing types.
Compared with VACE-1.3B, a representative generative model to construct paired data, UE-Edit achieves a $\textbf{44.8} \times$ speedup while consuming less peak GPU memory.
To bridge the appearance gap between rendered scenes and real-world videos, we propose \textbf{Scene-Editing Decoupled Adaptation}, which separates scene appearance modeling from shared editing capability learning.
Extensive experiments demonstrate the effectiveness of our dataset and method in diverse editing tasks and their generalization to real-world videos.
\end{abstract}    
\section{Introduction}
\label{sec:intro}
Instruction-guided video editing aims to modify source videos according to user instructions while preserving unrelated content. 
Recent training-based methods~\cite{cheng2024consistent,qin2024instructvid2vid,effived2024} learn editing capabilities from source--instruction--target triplets, making the quality of paired data crucial to their performance. 
However, existing datasets~\cite{cheng2024consistent,insvie2025,senorita2025,ditto2026,he2025openve-3m,liang2026goku} largely rely on generative models to construct edited counterparts, as shown in~\figref{teaser} (a). 
Such approaches may introduce residual artifacts and unintended changes to subject identity and backgrounds, while limiting the diversity of editing types.
As illustrated in the top row of Fig.~\ref{fig:teaser} (b), removing the man leaves residual shadows, while object editing introduces unintended changes to the background and subject identity.
\textbf{These data-level imperfections can further propagate to trained models,} causing them to inherit such failure modes and compromise instruction following and non-target content preservation. 
This motivates \textit{a more controllable data construction paradigm that ensures precise correspondence between instructed edits and their visual outcomes while preserving non-target content.}

To this end, we explore controllable 3D scene manipulation as an alternative paradigm for constructing video editing datasets. 
We introduce \textbf{UE-Edit}, a unified data construction pipeline built on Unreal Engine (UE). 
Our key insight is to formulate paired data construction as a controlled intervention on a shared 3D scene.
Specifically, we render a source video from a baseline scene configuration, modify only the attributes specified by the editing instruction while keeping other configurations fixed, and render the resulting target video.
\textbf{This design ensures precise editing correspondence, preserves non-target scene configurations, and captures the visual consequences of each intervention.}
As illustrated in the second row of~\figref{teaser} (b), removing an object also removes its associated shadows, avoiding residual artifacts, while modifying appearance preserves subject identity and the surrounding background.

\begin{figure}[t]
\centering
\includegraphics[width=1\linewidth]{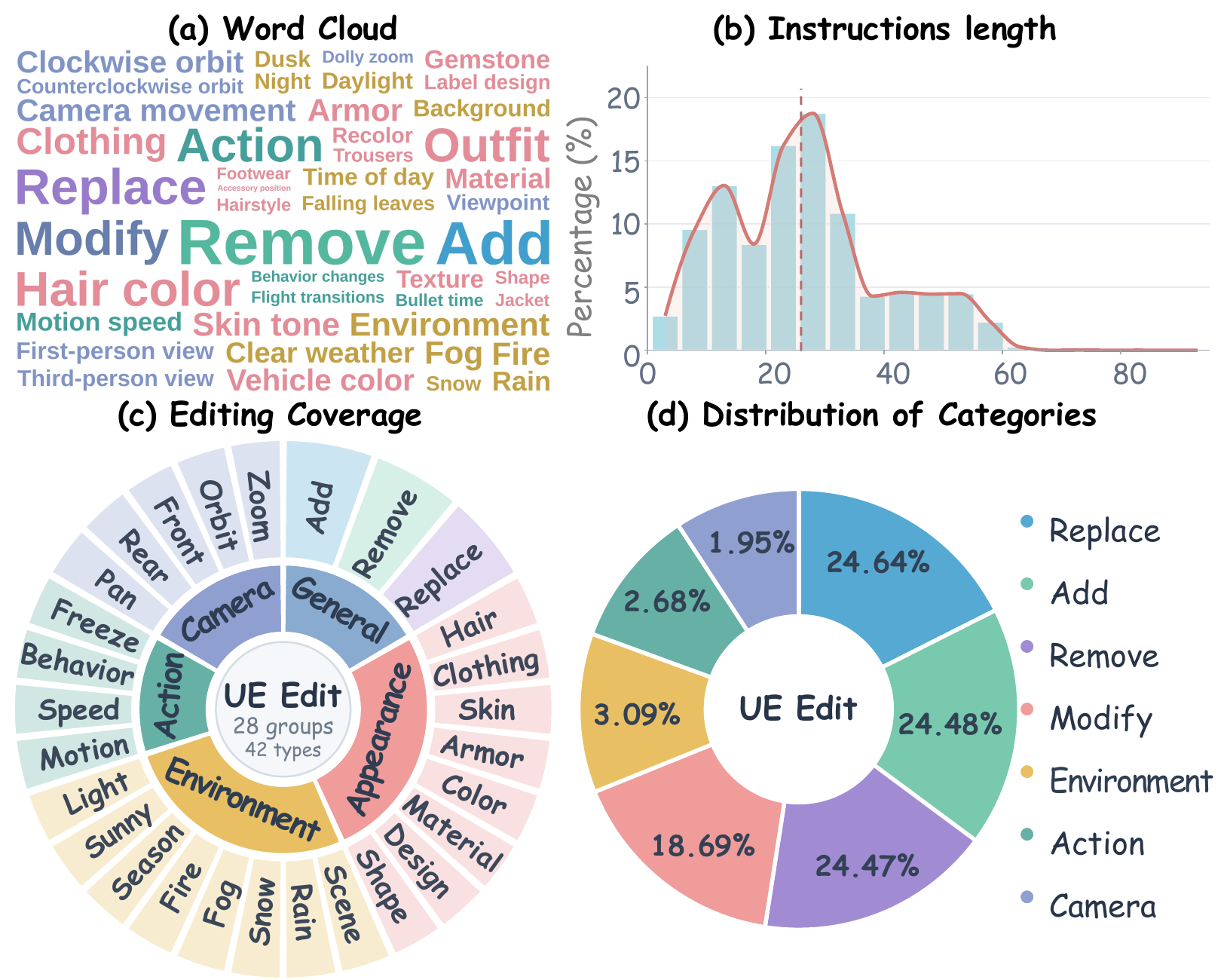}
\vspace{-3 mm}
\caption{\textbf{Statistics of UE-Edit-410K.} (a) word cloud of editing terms. (b) instruction-length distribution. (c) hierarchical taxonomy covering 28 editing groups and 42 fine-grained types. and (d) sample distribution.}
\label{fig:dataset_statistics}
\vspace{-3 mm}
\end{figure}

UE-Edit further supports scalable data construction by retaining the scene configuration of each rendered video. 
These configurations allow the pipeline to organize compatible source--target pairs and automatically generate corresponding editing instructions, with scene assembly, rendering, and quality validation seamlessly integrated.
Using this workflow, we construct \textbf{UE-Edit-410K}, comprising 410,445 source--instruction--target triplets from 177,740 unique recordings across $41$ UE scenes, covering $28$ editing groups and $42$ fine-grained editing types, including object addition, removal, replacement, attribute modification, background editing, and camera trajectory changes, as shown in~\figref{dataset_statistics}.
Compared with VACE-1.3B~\cite{vace2025}, a common generative-model-based baseline for paired video editing data construction, our lightweight and automated pipeline achieves a $\textbf{44.8}\times$ speedup per case while consuming less peak GPU memory.
Overall, UE-Edit combines high-quality paired supervision, scalable dataset generation, and efficient pair rendering in a unified pipeline.

\begin{figure*}[t]
\centering
\includegraphics[width=\textwidth]{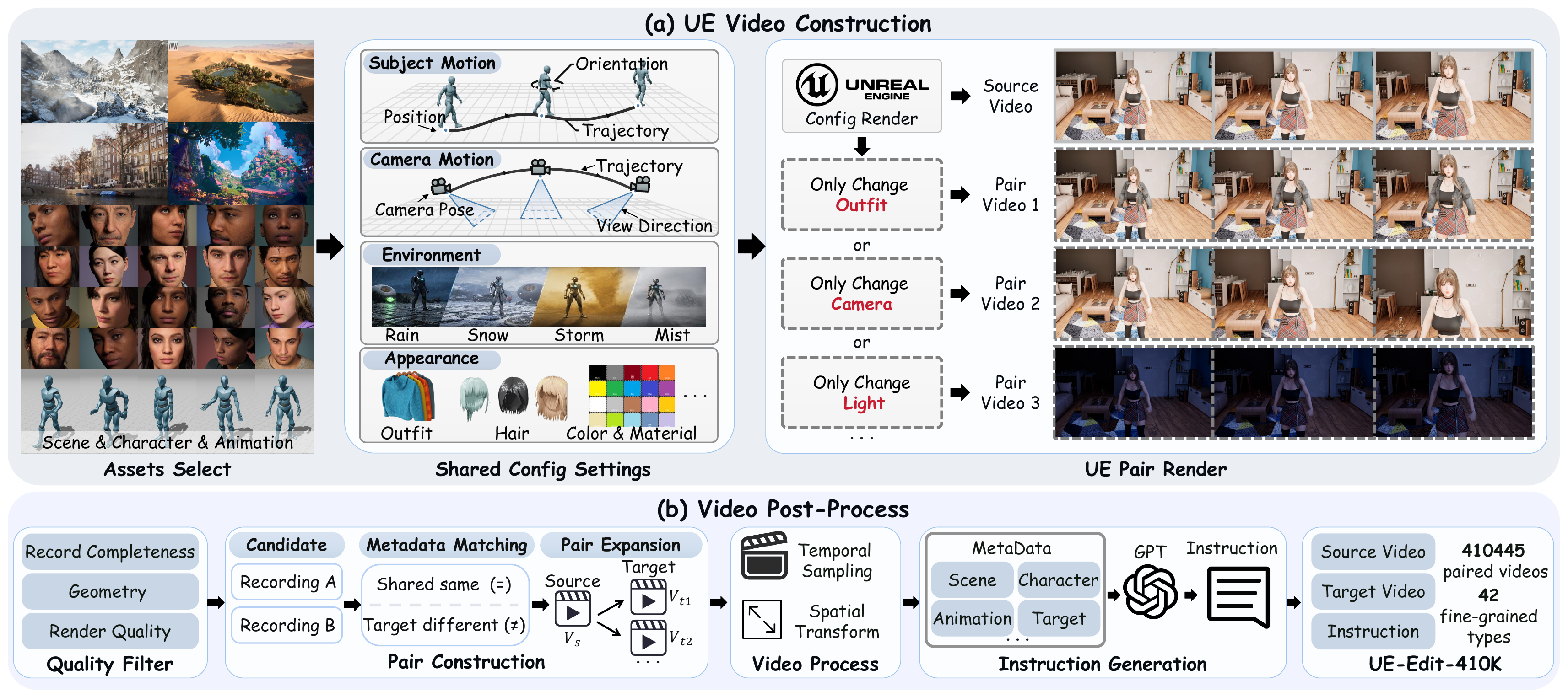}
\vspace{-3 mm}
\caption{\textbf{UE-Edit data construction pipeline.}
(a) Controlled UE rendering: Scene assets and recording parameters are configured to render a source video and multiple target variants from a shared baseline, modifying only the factors specified by each editing task.
(b) Metadata-guided post-processing: Configuration differences are used to organize source--target pairs and generate editing instructions, followed by pair validation and synchronized video processing to produce source--instruction--target triplets.}
\vspace{-3 mm}
\label{fig:pipeline}
\end{figure*}

Despite these advantages, UE-rendered videos exhibit domain gaps in appearance, motion patterns, and scene characteristics compared with real-world videos. 
Directly training on UE data may entangle scene-specific visual characteristics with transferable editing capabilities, limiting cross-domain generalization.
To address this gap, we propose \textbf{Scene-Editing Decoupled Adaptation (SEDA)}, which separates scene-specific appearance adaptation from shared editing capability learning.
Specifically, SEDA trains Scene Appearance Adapters (SAAs) on individual UE scenes, then freezes them while training a shared Cross-Scene Editing Adapter (CEA) on paired triplets with rolling SAA selection. At inference, a target-domain appearance adapter replaces the UE-specific SAA, while the CEA remains fixed, enabling cross-domain editing without retraining the shared adapter. 
As shown in~\figref{teaser} (c), models trained on UE-Edit successfully generalize to real-world videos, producing more faithful edits that better follow the instructions while preserving unrelated content than models trained on generative-model-based datasets.

Extensive quantitative and qualitative results validate that our approach supports faithful, temporally consistent editing across various tasks, preserves non-target content, and generalizes from UE-rendered scenes to real-world videos.
Our contributions are summarized as follows:
\begin{compactitem}
    \item We introduce UE-Edit, a controllable pipeline for constructing instruction-guided editing pairs through explicit 3D scene manipulation.
    \item We construct UE-Edit-410K, comprising 410,445 editing triplets covering diverse operations, including background and camera changes.
    \item We propose SEDA, which decouples scene appearance modeling from editing capability learning to enable transfer from rendered scenes to real-world videos.
\end{compactitem}
\section{Related Work}
\label{sec:related_work}

\Paragraph{Video Editing.}
Instruction-guided video editing modifies source videos according to user instructions, ranging from appearance changes to structural and motion edits \cite{decart2025lucyedit, ditto2026, li2025ic, kiwiedit2026}.
Existing approaches either extend image editing to videos through key-frame modification and temporal propagation, as in AnyV2V~\cite{ku2024anyv2v} and StableV2V~\cite{liu-etal-2024-stablev2v}, or directly leverage video diffusion models, such as Omni-Video~\cite{tan2025omni} and LucyEdit~\cite{decart2025lucyedit}.
Recent flow-based video editing methods further improve temporal consistency and editing stability~\cite{cao2026mlv, chen2026flowanchor}.
Despite these advances, complex structural and motion-level edits remain challenging. UE-Edit supports both general and specialized editing operations, including camera and environment editing.

\Paragraph{Generative-Model-Based Editing Dataset Construction.}
Due to the scarcity of paired video editing data, existing datasets largely rely on generative models to synthesize edited counterparts.
InsV2V~\cite{cheng2024consistent} generates paired videos from textual descriptions, while subsequent datasets, including InsViE-1M~\cite{insvie2025}, Señorita-2M~\cite{senorita2025}, and Ditto-1M~\cite{ditto2026}, use real-world source videos and various editing models to construct edited counterparts.
OpenVE-3M~\cite{he2025openve-3m} and GOKU-2M~\cite{liang2026goku} further extend task coverage to spatially aligned, structural, and multi-step editing.
However, generative pipelines offer limited control over scene configurations and non-target content, while restricting coverage to operations that existing models can reliably perform. In contrast, UE-Edit uses direct Unreal Engine rendering to construct precisely controlled pairs with consistent non-target content.

\Paragraph{3D-Simulation-Based Data Construction.}
3D simulators enable controllable data generation through explicit manipulation of scene configurations, object interactions, and camera trajectories, and have been increasingly used to generate training videos for world models and video generation.
For video editing, ROSE~\cite{rose2025}, MoCha~\cite{mocha2026}, and RelightMaster~\cite{bian2025relightmaster} explore simulation-based data construction for object removal, character replacement, and video relighting, respectively.
Unlike these task-specific efforts, UE-Edit provides a unified UE-based pipeline for constructing paired videos across diverse editing operations.

\section{Constructing Paired Video Editing Data in Unreal Engine}
\label{sec:dataset}

We propose a semi-automatic Unreal Engine (UE)-based pipeline to construct large-scale paired video editing data with precise source--target correspondence.
Our key insight is to leverage the controllable scene states in UE to construct both videos from a shared scene configuration, rather than independently generating source and target videos.
Specifically, we modify only the scene factors associated with a designated editing objective while keeping non-target scene settings fixed, ensuring that source--target differences reflect the intended edit and its visual consequences.
By further leveraging scene metadata, our pipeline supports systematic pair construction and instruction generation.
As illustrated in \figref{pipeline}, the overall pipeline consists of three stages: controlled scene rendering, metadata-guided pair construction, and instruction generation with quality validation.

\subsection{Controlled Scene Rendering}

We represent each recording with a complete UE configuration $\mathbf{p}$ specifying scene geometry, subjects, materials, lighting, subject motion, camera placement and trajectory, timing, and rendering settings.
These parameters determine the video content and its temporal evolution.
Scenes and characters are selected manually.
An agent plans camera placements and trajectories, configures recording settings, and completes the baseline configuration $\mathbf{p}_0$.
The agent renders the source video from this configuration and stores it with its configuration metadata.

For each editing objective, the agent identifies the affected subjects or components and maps the semantic requirement to corresponding UE parameters.
A color edit changes an object's material attributes, whereas more complex operations may require coordinated adjustments across several parameters.
Each target configuration $\mathbf{p}_e$ is derived independently from the same baseline $\mathbf{p}_0$, modifying only the parameters required by the operation.
Camera and motion parameters change only when targeted.
The agent controls rendering with shared temporal sampling and unchanged non-target settings, while the renderer naturally updates visibility, occlusion, and shadows.
Each target video is stored with its configuration metadata.
Before pair construction, the agent filters recordings for incompleteness, geometry interpenetration, and rendering artifacts, retaining only valid videos for subsequent pairing.

\subsection{Metadata-Guided Pair Construction}

Only recordings passing quality checks enter metadata-guided pair construction, which verifies directly rendered pairs and identifies compatible combinations.
For an editing operation, let $\mathbf{m}$ denote the recorded control configuration, $\mathcal{T}$ denote the set of control attributes allowed to change and $\overline{\mathcal{T}}$ its complement among the recorded attributes.
A directed source--target pair $(V_s,V_t)$ must satisfy:
\begin{equation}
\begin{aligned}
\mathbf{m}_{\mathcal{T}}(V_s)
&\neq
\mathbf{m}_{\mathcal{T}}(V_t),\\
\mathbf{m}_{\overline{\mathcal{T}}}(V_s)
&=
\mathbf{m}_{\overline{\mathcal{T}}}(V_t).
\end{aligned}
\label{eq:metadata_pairing}
\end{equation}

These constraints require a difference within the designated attribute set and agreement in all remaining recorded attributes; this difference must also constitute a valid instance of the editing operation.
Derived visual effects, such as changed shadows, are not constrained to remain identical.

The agent uses these constraints to organize candidate pairs and expand supervision through recording reuse.
A baseline video can serve as the source for multiple edited variants, reducing repeated source rendering.
Compatible recordings can also be recombined into additional pairs without further rendering.
When the inverse operation is semantically valid, the reverse direction is retained as a candidate for subsequent pair validation and instruction generation.

\subsection{Pair Validation and Instruction Generation}

The agent processes each candidate pair using synchronized temporal sampling and spatial transformations, preserving the visible content required to express the edit.
It then examines both videos and their metadata to verify that the intended transformation is visible and reject unrelated changes, while allowing edit-induced visibility and shadow differences.
For each valid pair, the agent automatically generates an instruction from the directed metadata difference, specifying the operation, affected subject, and desired change.
It subsequently reviews the videos alongside their metadata to confirm that the instruction accurately describes the observed edit.
Accepted source--instruction--target triplets are exported with operation labels, scene identifiers, and configuration metadata, retaining traceability to the shared scene configurations.

\begin{figure*}[t]
\centering
\includegraphics[width=\textwidth]{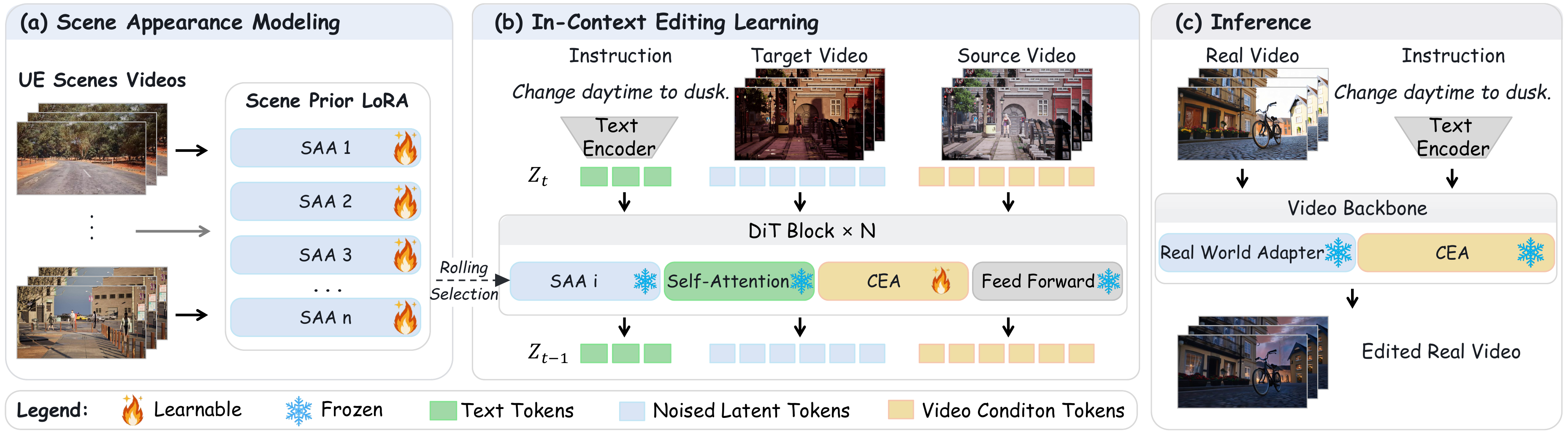}
\vspace{-6 mm}
\caption{\textbf{Scene-Editing Decoupled Adaptation.}
(a) Scene appearance modeling: Scene Appearance Adapters (SAAs) are independently trained on UE videos to capture scene-dependent visual priors.
(b) In-context editing learning: A Cross-Scene Editing Adapter (CEA) is optimized, while the corresponding SAAs remain frozen and are rolling selected across scenes.
(c) Real-world adaptation: At inference, SAA is replaced with a real-world Adapter, while the CEA remains fixed to transfer the learned editing capability to real-world videos.}
\label{fig:seda}
\vspace{-3 mm}
\end{figure*}

\subsection{Details of UE-Edit}

UE-Edit contains 410,445 source--instruction--target triplets constructed from 177,740 unique recordings across $41$ UE scenes.
It includes 1,975 subject categories and $173$ motion patterns, spanning $42$ fine-grained editing tasks such as object addition, removal, replacement, attribute modification, background editing, and camera trajectory changes.
The dataset comprises 389,745 subject-editing, 8,022 camera-editing, and 12,678 scene-editing triplets.
Each source and target clip contains $81$ frames at $1080$p resolution and $16$ fps, lasting approximately $5$ seconds.
Alongside the paired videos and verified instructions, each triplet includes its operation label, scene identifier, and source and target configuration metadata, supporting task-specific selection, scene-based grouping, and traceability to the underlying scene interventions.


\section{Scene-Editing Decoupled Adaptation}
\label{sec:seda}

UE provides precise editing supervision, yet its rendered videos inevitably exhibit synthetic appearance characteristics, including scene geometry, materials, lighting, and rendering styles, which differ from those of real-world videos.
An editor trained directly on these videos may entangle instruction-dependent transformations with scene-specific appearance cues, limiting its generalization to real-world inputs.
We propose Scene-Editing Decoupled Adaptation (SEDA), comprising scene-specific \textbf{Scene Appearance Adapters (SAAs)} $\{\psi_g\}_{g=1}^{G}$ and a shared \textbf{Cross-Scene Editing Adapter (CEA)} $\phi$, where $G$ denotes the number of UE scenes used for SAA training, and $g$ indexes a scene.
The SAAs model scene-dependent visual distributions in the target denoising pathway, while the CEA learns instruction-dependent transformations through the conditioning pathway.
Both are implemented as LoRA modules on a frozen video generation backbone.
As illustrated in \figref{seda}, SEDA first learns appearance adapters independently, then freezes them for shared editing learning, and finally replaces them with a real-world appearance adapter for inference.

\begin{table*}[t]
    \centering
    \footnotesize
    \setlength{\tabcolsep}{3pt}
    \renewcommand{\arraystretch}{1.12}
    \caption{\textbf{Quantitative comparison on general editing tasks}.
    The \textbf{best} and \underline{second-best} results are high-lighted in \textbf{bold} and \underline{underlined}, respectively.}
    \vspace{-3 mm}
    \begin{tabular*}{\textwidth}{@{\extracolsep{\fill}}l*{10}{c}@{}}
        \toprule
        \multirow{2}{*}{Method}
        & \multicolumn{1}{c}{Text Alignment}
        & \multicolumn{1}{c}{Temporal Consistency}
        & \multicolumn{4}{c}{Content Preservation}
        & \multicolumn{4}{c}{VLM Evaluation} \\
        \cmidrule(lr){2-2}
        \cmidrule(lr){3-3}
        \cmidrule(lr){4-7}
        \cmidrule(lr){8-11}
        & \textbf{CLIP-T$\uparrow$}
        & \textbf{CLIP-F$\uparrow$}
        & \textbf{LPIPS$\downarrow$}
        & \textbf{PSNR$\uparrow$}
        & \textbf{BG-LPIPS$\downarrow$}
        & \textbf{BG-PSNR$\uparrow$}
        & \textbf{IF$\uparrow$}
        & \textbf{RQ$\uparrow$}
        & \textbf{EE$\uparrow$}
        & \textbf{GeoAgg$\uparrow$} \\
        \midrule

        KIWI-Edit~\cite{kiwiedit2026}
        & 23.83
        & \underline{0.9832}
        & 0.302
        & 17.34
        & 0.241
        & 20.39
        & 3.283
        & 3.344
        & 3.211
        & 3.255 \\

        Lucy-Edit~\cite{decart2025lucyedit}
        & 24.41
        & 0.9821
        & \textbf{0.177}
        & \textbf{21.10}
        & \underline{0.133}
        & \textbf{24.86}
        & 2.556
        & 3.309
        & \underline{3.311}
        & 2.704 \\

        DITTO~\cite{ditto2026}
        & \underline{24.42}
        & 0.9821
        & 0.283
        & 16.33
        & 0.229
        & 18.43
        & 2.872
        & 3.335
        & 3.116
        & 2.930 \\

        ReCo~\cite{zhang2025region}
        & 24.21
        & 0.9825 
        & 0.298
        & 15.75
        & 0.206
        & 20.29
        & \underline{3.295} 
        & \underline{3.377}
        & 3.212
        & \underline{3.261} \\

        Ours
        & \textbf{25.15}  
        & \textbf{0.9840}
        & \underline{0.206}
        & \underline{19.68}
        & \textbf{0.129} 
        & \underline{23.29}
        & \textbf{3.304}  
        & \textbf{3.436} 
        & \textbf{3.369}
        & \textbf{3.283} \\

        \bottomrule
    \end{tabular*}
    \label{tab:main_comparison}
    \vspace{-5 mm}
\end{table*}

\subsection{Decoupled Appearance and Editing Learning}

\Paragraph{Scene Appearance Modeling.}
We group UE videos by scene and independently train an SAA $\psi_g$ for text-conditioned video generation using text--video pairs from scene $g$, without editing supervision.
This stage captures the scene's visual distribution, including geometry, materials, and lighting.
The resulting adapter bank supplies a pretrained appearance model for each scene during editing learning.

\Paragraph{In-Context Editing Learning.}
We formulate editing as in-context generation, using the source video and instruction to condition the target.
Given source and target latents $z_s$ and $z_t$, we keep the source clean and inject noise only into the target:
\begin{equation}
z_\sigma=(1-\sigma)z_t+\sigma\epsilon,
\label{eq:flow}
\end{equation}
where $\epsilon\sim\mathcal{N}(0,I)$ and $\sigma\in[0,1]$.
The source and noisy target are concatenated along the sequence dimension:
\begin{equation}
Z_{\mathrm{input}}=[z_s;z_\sigma].
\label{eq:input_concat}
\end{equation}

The instruction embedding $c(\mathcal{I})$ is supplied separately.
Asymmetric attention allows target queries to access the source and instruction conditions while preventing conditioning queries from accessing noisy target tokens, keeping the conditioning representations independent of target noise.

Within this architecture, the SAA $\psi_g$ modulates target denoising to supply the scene's visual prior.
The CEA $\phi$ introduces low-rank Q/K/V updates on the conditioning side, adapting how source content and instructions guide target generation.
Its role includes instruction-dependent appearance changes, such as color or material edits, which are learned as source-to-target transformations.

We partition the editing data into scene-specific subsets $\mathcal{D}=\bigcup_{g=1}^{G}\mathcal{D}_g$ and activate the corresponding frozen $\psi_g$ for each subset.
With the backbone and appearance adapters frozen, editing supervision updates only the shared CEA.
We optimize $\phi$ through conditional flow matching:
\begin{equation}
\mathcal{L}_{\mathrm{edit}}
=
\mathbb{E}
\left[
w(\sigma)
\frac{
\left\|
\hat v_{\theta,\phi,\psi_g}
(Z_{\mathrm{input}},c(\mathcal{I}),\sigma)-v^*
\right\|_2^2
}{D}
\right],
\label{eq:edit_loss}
\end{equation}
\begin{equation}
w(\sigma)=C\left[\kappa(\sigma)-\kappa(0)\right],
\label{eq:scheduler_weight}
\end{equation}
where $\theta$ denotes the frozen backbone, $v^*=\epsilon-z_t$ is the target velocity, $\hat v$ denotes the velocity prediction on target tokens, $w(\sigma)$ is the scheduler weight, $\kappa$ is a Gaussian function centered at $\sigma=\frac{1}{2}$, $C$ is a normalization constant, and $D$ is the number of target-latent elements.
We alternate between scene-specific batches while retaining $\phi$ and its optimizer states.
This exposes the same editing parameters to diverse scene distributions while holding their appearance models fixed, encouraging the CEA to learn transformations that remain useful across scenes.

\subsection{Real-World Appearance Adaptation}

This decomposition allows appearance adaptation while preserving the learned editing parameters.
We independently train a real-world appearance adapter $\psi_{\mathrm{real}}$ on unpaired real-world videos, following the same appearance-learning strategy as the UE adapters.
At inference, $\psi_{\mathrm{real}}$ replaces the UE-specific SAA and operates alongside the unchanged CEA $\phi$ within the same in-context editing architecture.
The real-world adapter supplies the corresponding visual prior, while $\phi$ applies the transformations learned from UE editing supervision.
This replacement supports synthetic-to-real transfer without paired real-world editing data or retraining $\phi$.

\begin{table}[t]
    \centering
    \footnotesize
    \setlength{\tabcolsep}{2.5pt}
    \renewcommand{\arraystretch}{1.08}
    \caption{\textbf{VLM-based evaluation on specialized editing tasks}.
    UE-Edit is compared with task-specific baselines for camera editing (top) and environmental editing (bottom).}
    \vspace{-3 mm}
    \label{tab:special_vlm}
    \begin{tabular*}{\columnwidth}
    {@{\extracolsep{\fill}}lcccc@{}}
        \toprule
        Method & \textbf{IF$\uparrow$} & \textbf{RQ$\uparrow$} & \textbf{EE$\uparrow$} & \textbf{GeoAgg$\uparrow$} \\
        \midrule
       
        ReCamMaster~\cite{bai2025recammaster}
        & 1.478 
        & 2.342  
        & \textbf{2.951} 
        & 1.659 \\
        
        TrajectoryCrafter~\cite{yu2025trajectorycrafter}
        & \underline{1.863} 
        & \underline{3.134} 
        & 1.944
        & \underline{2.183} \\
        
        Ours
        & \textbf{2.061} 
        & \textbf{3.192} 
        & \underline{2.603}
        & \textbf{2.382} \\

        \midrule
        
        WeatherCrafter~\cite{qian2026semantic}
        & 1.106 
        & \underline{3.069} 
        & \underline{3.259} 
        & \underline{2.127} \\
        
        RelightVid~\cite{fang2025relightvid}
        & \underline{1.955} 
        & 2.676 
        & 2.479 
        & 1.456  \\
        
        Ours
        & \textbf{3.014} 
        & \textbf{3.522}
        & \textbf{3.297}
        & \textbf{3.056} \\

        \bottomrule
    \end{tabular*}
    \vspace{-5 mm}
\end{table}

\section{Experiments}
\label{sec:experiments}

\subsection{Experimental Setup}
\label{sec:experimental_setup}

\Paragraph{Implementation details.}
We implement our editing model using the pretrained Wan2.2-TI2V-5B backbone~\cite{wan2025wan}.
All training and inference videos are standardized to $81$ frames at $832\times480$ resolution and $16$ FPS. 
SAAs and CEAs use a learning rate of $1\times10^{-4}$, LoRA rank $64$, and batch size $16$ on two NVIDIA A800 GPUs. 
Each SAA is trained for 5,000 steps on approximately 2,000 clips from its scene.
The general-editing CEA is trained for 8,000 steps on 64K balanced pairs covering four editing types.
Two task-specific CEAs handle camera and environmental editing, each trained for 2,000 steps on $8$K corresponding pairs.
For real-domain adaptation, we train a real-world adapter (RA) for 5,000 steps on 2,000 clips from RealCam-Vid~\cite{zheng2025realcam} and DL3DV~\cite{ling2024dl3dv}, using the same configuration as the SAAs.


\Paragraph{Benchmarks and baselines.}
We construct UE-Edit-Bench with $557$ video--instruction pairs: $263$ for general editing and $294$ for specialized camera and environmental editing.
It combines examples from FiVE-Bench~\cite{li2025five}, IVEBench~\cite{chen2026ivebench}, OpenVE-Bench~\cite{he2025openve-3m}, and EditVerseBench~\cite{ju2026editverse}, together with additional source videos from Pexels.
It covers localized edits, camera motion changes, and environmental modifications.
For general editing, we compare with KIWI-Edit~\cite{kiwiedit2026}, Lucy-Edit~\cite{decart2025lucyedit}, DITTO~\cite{ditto2026}, and ReCo~\cite{zhang2025region}. For specialized editing, we compare with ReCamMaster~\cite{bai2025recammaster} and TrajectoryCrafter~\cite{yu2025trajectorycrafter} for camera editing, and RelightVid~\cite{fang2025relightvid} and WeatherCrafter~\cite{qian2026semantic} for environmental editing.

\begin{figure*}[t]
    \centering
    \includegraphics[width=\textwidth]{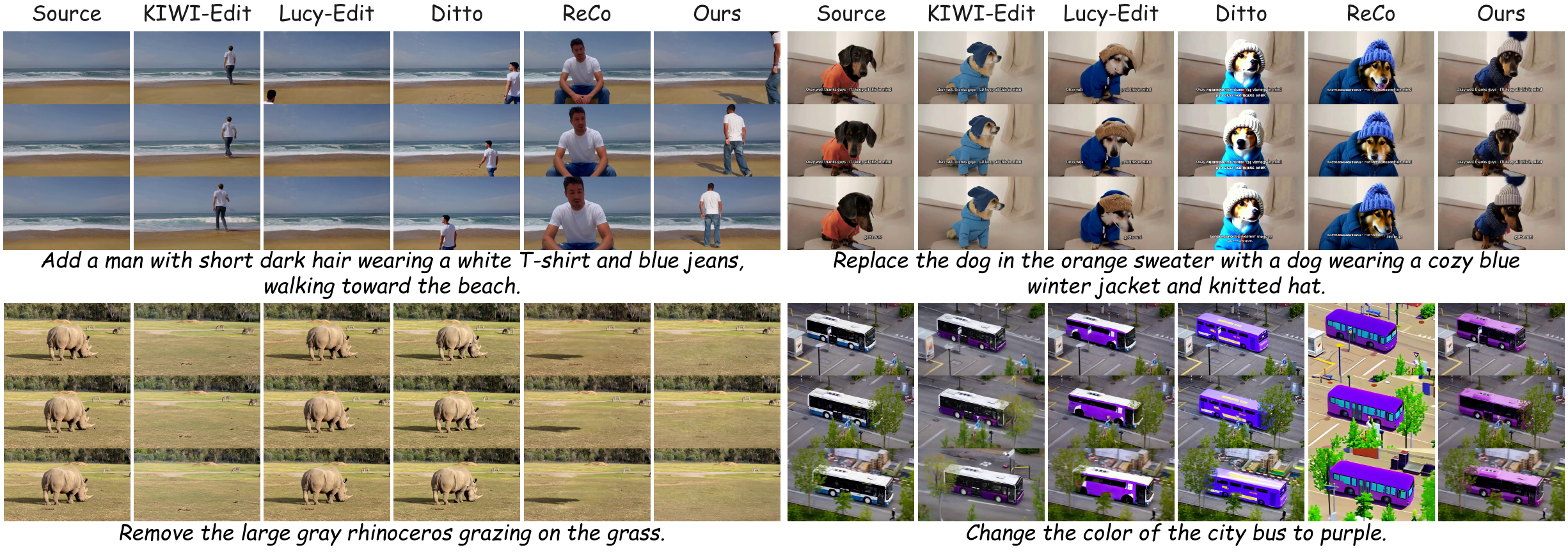}
    \vspace{-6 mm}
    \caption{\textbf{Qualitative comparison on general editing tasks}.
    UE-Edit follows editing instructions more faithfully while better preserving unedited scene content and temporal consistency.}
    \label{fig:general_qualitative}
    \vspace{-3 mm}
\end{figure*}

\begin{figure*}[t]
    \centering
    \includegraphics[width=\textwidth]{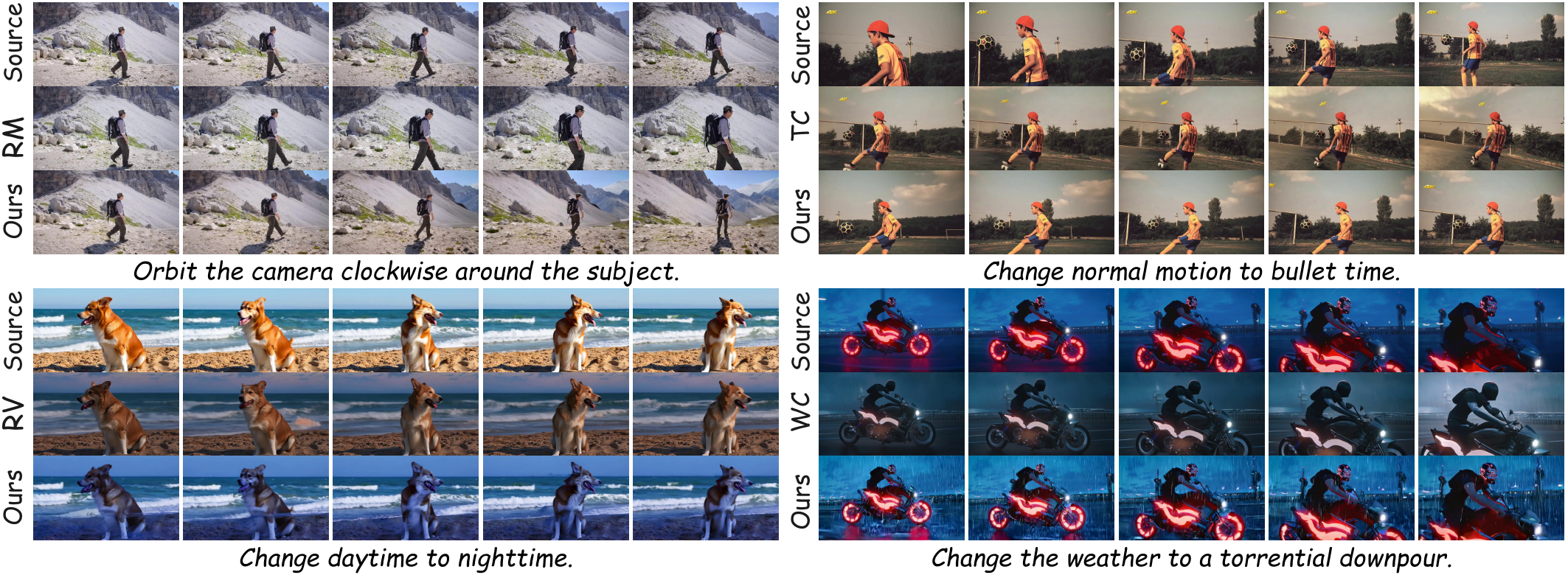}
    \vspace{-6 mm}
    \caption{\textbf{Qualitative comparison on camera and environmental editing}. UE-Edit more faithfully produces the requested camera motions, temporal effects, and environmental changes while maintaining visual fidelity and temporal consistency. RM, TC, RV, and WC denote ReCamMaster~\cite{bai2025recammaster}, TrajectoryCrafter~\cite{yu2025trajectorycrafter}, RelightVid~\cite{fang2025relightvid}, and WeatherCrafter~\cite{qian2026semantic}, respectively. }
    \label{fig:complex_qualitative}
    \vspace{-3 mm}
\end{figure*}

\begin{table*}[t]
    \centering
    \footnotesize
    \setlength{\tabcolsep}{3pt}
    \renewcommand{\arraystretch}{1.12}
    \caption{\textbf{Quantitative ablation of SAA and the real-world adapter}.}
    \begin{tabular*}{\textwidth}{@{\extracolsep{\fill}}l*{10}{c}@{}}
        \toprule
        \multirow{2}{*}{Method}
        & \multicolumn{1}{c}{Text Alignment}
        & \multicolumn{1}{c}{Temporal Consistency}
        & \multicolumn{4}{c}{Content Preservation}
        & \multicolumn{4}{c}{VLM Evaluation} \\
        \cmidrule(lr){2-2}
        \cmidrule(lr){3-3}
        \cmidrule(lr){4-7}
        \cmidrule(lr){8-11}
        & \textbf{CLIP-T$\uparrow$}
        & \textbf{CLIP-F$\uparrow$}
        & \textbf{LPIPS$\downarrow$}
        & \textbf{PSNR$\uparrow$}
        & \textbf{BG-LPIPS$\downarrow$}
        & \textbf{BG-PSNR$\uparrow$}
        & \textbf{IF$\uparrow$}
        & \textbf{RQ$\uparrow$}
        & \textbf{EE$\uparrow$}
        & \textbf{GeoAgg$\uparrow$} \\
        \midrule

        FEA
        & 23.73 
        & \underline{0.9815} 
        & 0.216 
        & \underline{19.28}
        & \underline{0.135} 
        & \underline{22.89}
        & 3.044 
        & \underline{3.416} 
        & \underline{3.300}
        & \underline{3.099} \\

        w/o SAA
        & 24.36 
        & 0.9770 
        & 0.384 
        & 14.57
        & 0.307 
        & 16.25
        & 2.387 
        & 3.084 
        & 2.922
        & 2.544 \\

        \midrule
        
        PFT
        & \underline{24.82} 
        & 0.9810 
        & \underline{0.213}
        & 18.32 
        & 0.163 
        & 21.87 
        & \underline{3.071} 
        & 3.367 
        & 3.184 
        & 3.021 \\

        w/o RA
        & 23.96 
        & 0.9793 
        & 0.281 
        & 16.95
        & 0.189 
        & 21.27
        & 3.051 
        & 3.344 
        & 2.991 
        & 2.996 \\

        \midrule

        Ours
        & \textbf{25.15} 
        & \textbf{0.9840} 
        & \textbf{0.206}
        & \textbf{19.68} 
        & \textbf{0.129} 
        & \textbf{23.29}
        & \textbf{3.304} 
        & \textbf{3.436} 
        & \textbf{3.369}
        & \textbf{3.283} \\

        \bottomrule
    \end{tabular*}
    \label{tab:rolling_ablation_metrics}
\end{table*}

\begin{figure*}[t]
    \centering
    \includegraphics[width=\textwidth]{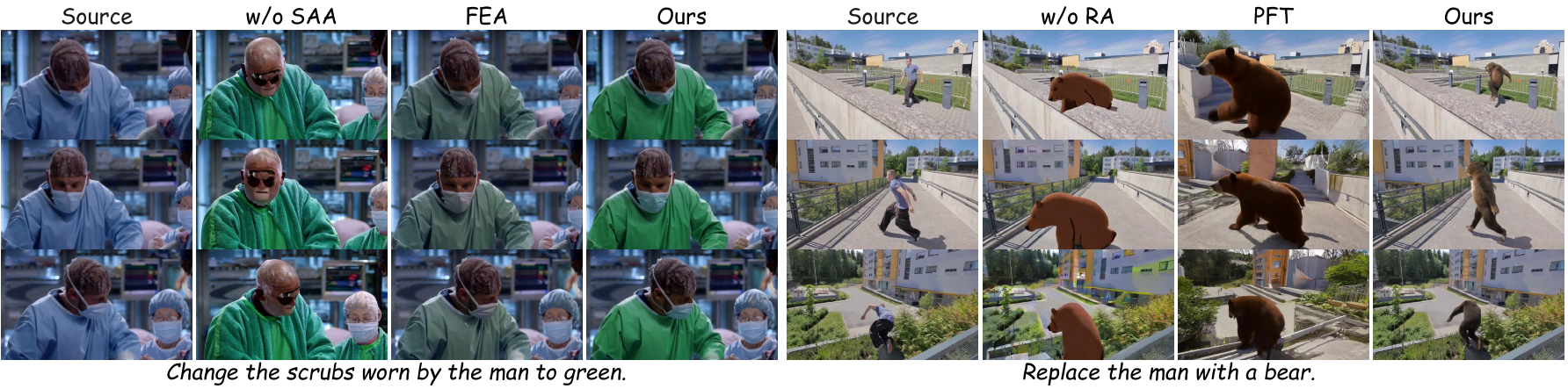}
    \caption{
    \textbf{Qualitative ablation of SAA and the real-world adapter}.
    SAA (left) improves editing accuracy and subject identity preservation, while the real-world adapter (right) improves adaptation to real videos and reduces unintended scene changes.
    }
    \label{fig:rolling_ablation_qualitative}
    \vspace{-3 mm}
\end{figure*}

\begin{table}[t]
    \centering
    \footnotesize
    \setlength{\tabcolsep}{4pt}
    \renewcommand{\arraystretch}{1.2}
    \caption{\textbf{Data construction efficiency}. Our UE-Edit constructs data faster and uses less GPU memory.}
    \label{tab:production_cost}
    \begin{tabular*}{\columnwidth}
    {@{\extracolsep{\fill}}lcc@{}}
        \toprule
        Method
        & \textbf{Production Time (s)$\downarrow$}
        & \textbf{Peak GPU Memory (MiB)$\downarrow$} \\
        \midrule
        VACE-1.3B
        & 558.04
        & 24,499  \\

        Ours
        & \textbf{12.47}
        & \textbf{15,589} \\
        \bottomrule
    \end{tabular*}
\end{table}

\Paragraph{Evaluation Metrics.}
We use complementary automatic and VLM-based metrics to assess editing accuracy, temporal consistency, and content preservation.
\textbf{(a) Text Alignment.} CLIP-T measures semantic alignment between the edited video and the editing instruction.
\textbf{(b) Temporal Consistency.} CLIP-F measures feature similarity between consecutive frames.
\textbf{(c) Content Preservation.} LPIPS and PSNR measure full-frame perceptual and pixel-level differences from the source video.
BG-LPIPS and BG-PSNR assess background preservation using object masks extracted with GroundingDINO~\cite{liu2024grounding} and SAM2~\cite{ravi2025sam}.
We interpret these source-referenced metrics jointly with editing accuracy.
\textbf{(d) VLM-based Evaluation.} VEFX-Reward-32B, based on Qwen3-VL-32B-Instruct~\cite{gao2026vefx}, assesses Instruction Following (IF), Rendering Quality (RQ), and Edit Exclusivity (EE), covering editing accuracy, visual quality and temporal stability, and preservation of unrequested content, respectively.
GeoAgg summarizes their joint performance through weighted geometric aggregation of normalized scores.


\subsection{Comparisons with Baselines}
\label{sec:qualitative_evaluation}

\Paragraph{Quantitative evaluation.}
\tabref{main_comparison} reports general-editing performance.
UE-Edit combines the highest CLIP-T ($25.15$) and CLIP-F ($0.9840$) with the lowest BG-LPIPS ($0.129$), indicating accurate instruction alignment, temporal consistency, and background preservation.
It also achieves the highest IF, RQ, and EE scores, together with the best GeoAgg ($3.283$), supporting a favorable balance between executing requested edits and preserving unrelated content.
For specialized editing, \tabref{special_vlm} shows the highest GeoAgg for both camera ($2.382$) and environmental editing ($3.056$).
These results demonstrate that UE-rendered supervision, combined with our two-stage rolling-LoRA framework, supports both general and specialized video editing.

\Paragraph{Qualitative comparison.}
\figref{general_qualitative} illustrates localized editing and scene-consistent visual consequences.
UE-Edit adds a person with a plausible shadow, removes a grazing rhinoceros without disturbing the background, and changes a dog's outfit and a bus's color while retaining their identities and structures.
Competing methods often exhibit incomplete edits or unintended content changes.
\figref{complex_qualitative} further shows coherent clockwise orbiting and bullet-time camera motions, along with realistic nighttime reflections and torrential rain.
These examples demonstrate control over viewpoint and environmental conditions, with better scene consistency during camera changes and more coherent lighting and weather effects than competing methods.

\subsection{Ablation Studies}
\label{sec:ablation_studies}

\Paragraph{SAA ablation.}
We compare the full method with two variants, w/o SAA and Fixed-Scene Editing Adapter (FEA), to examine editing adaptation and the rolling training strategy.
In the left part of Fig.~\ref{fig:rolling_ablation_qualitative}, removing SAA causes severe deformation of the edited subject, while FEA produces less effective edits.
The full method yields more faithful and consistent results and achieves the best scores across all reported metrics in Table~\ref{tab:rolling_ablation_metrics}.
These findings support rolling adaptation for learning shared editing patterns while accounting for scene-specific style priors.

\Paragraph{Real-world adaptation ablation.}
We compare our real-world adapter with w/o RA and paired fine-tuning (PFT) to assess the transfer of UE-trained editing capability.
PFT further fine-tunes CEA for $500$ steps on $2,000$ model-generated editing pairs derived from real-world videos in Ditto-1M~\cite{ditto2026}, retaining other CEA training settings.
In the right part of Fig.~\ref{fig:rolling_ablation_qualitative}, w/o RA exhibits noticeable UE-specific 3D styles, while PFT introduces undesired changes to the original scene.
Table~\ref{tab:rolling_ablation_metrics} further shows better editing performance and background consistency with our adapter than either variant.
These results support replacing UE-specific SAAs with a real-world adapter at inference to transfer editing capability while reducing style leakage and preserving source content.

\subsection{Data Construction Efficiency}
We compare UE-Edit with VACE-1.3B~\cite{vace2025} using average per-video production time and GPU memory consumption over $1,000$ videos of $81$ frames on a single NVIDIA RTX 4090 GPU.
Our VACE-based construction baseline first extracts an editing mask from the source video and then generates the target through mask-conditioned inference.
Our UE pipeline reuses the scene configuration and Level Sequence, modifying the instructed parameters to render paired videos.
This reuse avoids mask extraction and diffusion sampling for each edited counterpart.
As shown in Table~\ref{tab:production_cost}, UE-Edit achieves a $44.8\times$ speedup while consuming considerably less GPU memory.
These results demonstrate efficient production of controlled editing pairs under the evaluated setting.

\section{Conclusion}
\label{sec:conclusion}
This work presents UE-Edit, a controllable pipeline that leverages explicit scene manipulation and rendering in Unreal Engine to construct high-quality paired data, reducing unintended source--target variations and supporting edits that existing generative models struggle to produce reliably. The resulting UE-Edit-410K dataset provides diverse, precisely controlled supervision, while SEDA bridges the synthetic-to-real appearance gap by decoupling scene-specific appearance adaptation from shared editing capability learning. Experiments demonstrate the effectiveness of both contributions across diverse editing tasks, highlighting the potential of controllable 3D environments for scalable video editing data construction and model training.

\clearpage

\section*{LLM Usage Statement}

We used ChatGPT (OpenAI) for language polishing, grammar correction, and improving the clarity and organization of selected manuscript passages, as well as for suggestions on figure layouts and caption wording.
During dataset construction, GPT-6.1 (OpenAI) was used to generate natural-language editing instructions from directed UE metadata differences, specifying the editing operation, affected subject, and desired change. It was also used to inspect source and target videos alongside their metadata to verify instruction–edit correspondence and support dataset quality control, including assessing recording completeness, editing correctness, and rendering quality. The model-assisted outputs were reviewed and validated by the authors.
For quantitative evaluation, we used VEFX-Reward-32B, based on Qwen3-VL-32B-Instruct, to assess Instruction Following (IF), Rendering Quality (RQ), and Edit Exclusivity (EE), as described in the experimental section. These scores are reported as model-based evaluation results rather than human judgments.
No generative AI tools were used to directly generate the figures or visual assets presented in this paper.
The authors reviewed and verified the AI-assisted manuscript content and model-assisted research outputs, and take full responsibility for the entire submission, including its scientific claims, data, results, and references.

{
    \small
    \bibliographystyle{ieeenat_fullname}
    \bibliography{main}

@String(ICCV= {Int. Conf. Comput. Vis.})

@String(ICME = {Int. Conf. Multimedia and Expo})

@String(ICCV  = {ICCV})

@String(ICME  =	{ICME})

@inproceedings{cheng2024consistent,
  title={Consistent video-to-video transfer using synthetic dataset},
  author={Cheng, Jiaxin and Xiao, Tianjun and He, Tong},
  booktitle={International Conference on Learning Representations},
  volume={2024},
  pages={16867--16879},
  year={2024}
}

@inproceedings{qin2024instructvid2vid,
  title={Instructvid2vid: Controllable video editing with natural language instructions},
  author={Qin, Bosheng and Li, Juncheng and Tang, Siliang and Chua, Tat-Seng and Zhuang, Yueting},
  booktitle={2024 IEEE International Conference on Multimedia and Expo (ICME)},
  pages={1--6},
  year={2024},
  organization={IEEE}
}

@misc{effived2024,
  title = {{EffiVED: Efficient Video Editing via Text-instruction Diffusion Models}},
  author = {Zhenghao Zhang and Zuozhuo Dai and Long Qin and Weizhi Wang},
  year = {2024},
  eprint = {2403.11568},
  archivePrefix = {arXiv},
  primaryClass = {cs.CV},
  url = {https://arxiv.org/abs/2403.11568},
  note = {Cited version: arXiv v2, June 2024}
}

@inproceedings{insvie2025,
  title = {{InsViE-1M: Effective Instruction-based Video Editing with Elaborate Dataset Construction}},
  author = {Yuhui Wu and Liyi Chen and Ruibin Li and Shihao Wang and Chenxi Xie and Lei Zhang},
  year = {2025},
  booktitle = {Proceedings of the IEEE/CVF International Conference on Computer Vision},
  url = {https://arxiv.org/abs/2503.20287}
}

@inproceedings{ditto2026,
  title = {{Scaling Instruction-Based Video Editing with a High-Quality Synthetic Dataset}},
  author = {Qingyan Bai and Qiuyu Wang and Hao Ouyang and Yue Yu and Hanlin Wang and Wen Wang and Ka Leong Cheng and Shuailei Ma and Yanhong Zeng and Zichen Liu and Yinghao Xu and Yujun Shen and Qifeng Chen},
  year = {2026},
  booktitle = {Proceedings of the IEEE/CVF Conference on Computer Vision and Pattern Recognition},
  url = {https://arxiv.org/abs/2510.15742}
}

@inproceedings{rose2025,
  title = {{ROSE: Remove Objects with Side Effects in Videos}},
  author = {Chenxuan Miao and Yutong Feng and Jianshu Zeng and Zixiang Gao and Hantang Liu and Yunfeng Yan and Donglian Qi and Xi Chen and Bin Wang and Hengshuang Zhao},
  year = {2025},
  booktitle = {Advances in Neural Information Processing Systems},
  url = {https://arxiv.org/abs/2508.18633}
}

@inproceedings{mocha2026,
  title = {{MoCha: End-to-End Video Character Replacement without Structural Guidance}},
  author = {Zhengbo Xu and Jie Ma and Ziheng Wang and Zhan Peng and Jun Liang and Jing Li},
  year = {2026},
  booktitle = {Proceedings of the IEEE/CVF Conference on Computer Vision and Pattern Recognition},
  url = {https://arxiv.org/abs/2601.08587}
}

@misc{senorita2025,
  title = {Se{\~n}orita-2M: A High-Quality Instruction-based Dataset for General Video Editing by Video Specialists},
  author = {Bojia Zi and Penghui Ruan and Marco Chen and Xianbiao Qi and Shaozhe Hao and Shihao Zhao and Youze Huang and Bin Liang and Rong Xiao and Kam-Fai Wong},
  year = {2025},
  eprint = {2502.06734},
  archivePrefix = {arXiv},
  primaryClass = {cs.CV},
  url = {https://arxiv.org/abs/2502.06734}
}

@misc{kiwiedit2026,
 title={Kiwi-Edit: Versatile Video Editing via Instruction and Reference Guidance},
 author={Yiqi Lin and Guoqiang Liang and Ziyun Zeng and Zechen Bai and Yanzhe Chen and Mike Zheng Shou},
 year={2026}, eprint={2603.02175}, archivePrefix={arXiv}, primaryClass={cs.CV},
 url={https://arxiv.org/abs/2603.02175}
}

@misc{decart2025lucyedit,
 title={Lucy Edit: Open-Weight Text-Guided Video Editing},
 author={{DecartAI Team}}, year={2025},
 url={https://d2drjpuinn46lb.cloudfront.net/Lucy_Edit__High_Fidelity_Text_Guided_Video_Editing.pdf}
}

@misc{zheng2025realcam,
 title={{RealCam-Vid}: High-resolution Video Dataset with Dynamic Scenes and Metric-scale Camera Movements},
 author={Guangcong Zheng and Teng Li and Xianpan Zhou and Xi Li},
 year={2025}, eprint={2504.08212}, archivePrefix={arXiv}, primaryClass={cs.CV},
 url={https://arxiv.org/abs/2504.08212}
}

@inproceedings{ling2024dl3dv,
 title={{DL3DV-10K}: A Large-Scale Scene Dataset for Deep Learning-based 3D Vision},
 author={Lu Ling and Yichen Sheng and Zhi Tu and Wentian Zhao and Cheng Xin and Kun Wan and Lantao Yu and Qianyu Guo and Zixun Yu and Yawen Lu and Xuanmao Li and Xingpeng Sun and Rohan Ashok and Aniruddha Mukherjee and Hao Kang and Xiangrui Kong and Gang Hua and Tianyi Zhang and Bedrich Benes and Aniket Bera},
 booktitle={Proceedings of the IEEE/CVF Conference on Computer Vision and Pattern Recognition},
 year={2024}, pages={22160--22169},
 url={https://openaccess.thecvf.com/content/CVPR2024/html/Ling_DL3DV-10K_A_Large-Scale_Scene_Dataset_for_Deep_Learning-based_3D_Vision_CVPR_2024_paper.html}
}

@inproceedings{ju2026editverse,
  title={Editverse: Unifying image and video editing and generation with in-context learning},
  author={Ju, Xuan and Wang, Tianyu and Zhou, Yuqian and Zhang, He and Liu, Qing and Zhao, Cherry and Zhang, Zhifei and Li, Yijun and Cai, Yuanhao and Liu, Shaoteng and others},
  booktitle={International Conference on Learning Representations},
  volume={2026},
  pages={137234--137255},
  year={2026}
}

@misc{vace2025,
 title={{VACE}: All-in-One Video Creation and Editing},
 author={Zeyinzi Jiang and Zhen Han and Chaojie Mao and Jingfeng Zhang and Yulin Pan and Yu Liu},
 year={2025}, eprint={2503.07598}, archivePrefix={arXiv}, primaryClass={cs.CV},
 url={https://arxiv.org/abs/2503.07598}
}

@article{zhang2025region,
  title={Region-constraint in-context generation for instructional video editing},
  author={Zhang, Zhongwei and Long, Fuchen and Li, Wei and Qiu, Zhaofan and Liu, Wu and Yao, Ting and Mei, Tao},
  journal={arXiv preprint arXiv:2512.17650},
  year={2025}
}

@article{ku2024anyv2v,
  title={AnyV2V: A Tuning-Free Framework for Any Video-to-Video Editing Tasks},
  author={Ku, Max and Wei, Cong and Ren, Weiming and Yang, Harry and Chen, Wenhu},
  journal={Transactions on Machine Learning Research},
  year={2024},
  eprint={2403.14468},
  archivePrefix={arXiv}
}

@misc{liu-etal-2024-stablev2v,
  title={StableV2V: Stablizing Shape Consistency in Video-to-Video Editing},
  author={Liu, Chang and Li, Rui and Zhang, Kaidong and Lan, Yunwei and Liu, Dong},
  year={2024},
  eprint={2411.11045},
  archivePrefix={arXiv},
  primaryClass={cs.CV}
}

@article{tan2025omni,
  title={Omni-Video: Democratizing Unified Video Understanding and Generation},
  author={Tan, Zhiyu and Yang, Hao and Qin, Luozheng and Gong, Jia and Yang, Mengping and Li, Hao},
  journal={arXiv preprint arXiv:2507.06119},
  year={2025}
}

@article{he2025openve-3m,
  title={OpenVE-3M: A Large-Scale High-Quality Dataset for Instruction-Guided Video Editing},
  author={He, Haoyang and Wang, Jie and Zhang, Jiangning and Xue, Zhucun and Bu, Xingyuan and Yang, Qiangpeng and Wen, Shilei and Xie, Lei},
  journal={arXiv preprint arXiv:2512.07826},
  year={2025}
}

@article{liang2026goku,
  title={Goku: A Million-Scale Universal Dataset and Benchmark for Instruction-Based Video Editing},
  author={Liang, Sen and Wang, Cong and Yu, Zhentao and Guan, Fengbin and Zhou, Zhengguang and Hu, Teng and Zhang, Youliang and Zhou, Yuan and Li, Xin and Lu, Qinglin and Chen, Zhibo},
  journal={arXiv preprint arXiv:2606.30599},
  year={2026}
}

@inproceedings{bai2025recammaster,
  title={Recammaster: Camera-controlled generative rendering from a single video},
  author={Bai, Jianhong and Xia, Menghan and Fu, Xiao and Wang, Xintao and Mu, Lianrui and Cao, Jinwen and Liu, Zuozhu and Hu, Haoji and Bai, Xiang and Wan, Pengfei and others},
  booktitle={2025 IEEE/CVF International Conference on Computer Vision (ICCV)},
  pages={14834--14844},
  year={2025},
  organization={IEEE}
}

@inproceedings{yu2025trajectorycrafter,
  title={Trajectorycrafter: Redirecting camera trajectory for monocular videos via diffusion models},
  author={Yu, Mark and Hu, Wenbo and Xing, Jinbo and Shan, Ying},
  booktitle={2025 IEEE/CVF International Conference on Computer Vision (ICCV)},
  pages={100--111},
  year={2025},
  organization={IEEE}
}

@article{fang2025relightvid,
  title={Relightvid: Temporal-consistent diffusion model for video relighting},
  author={Fang, Ye and Sun, Zeyi and Zhang, Shangzhan and Wu, Tong and Xu, Yinghao and Zhang, Pan and Wang, Jiaqi and Wetzstein, Gordon and Lin, Dahua},
  journal={arXiv preprint arXiv:2501.16330},
  year={2025}
}

@article{qian2026semantic,
  title={Semantic-Aware, Physics-Informed, Geometry-Grounded Weather Video Synthesis},
  author={Qian, Chenghao and Savov, Nedko and Kong, Lingdong and Jin, Yeying and Song, Rui and Li, Wenjing and Zhong, Zhun and Ma, Jiaqi and Markkula, Gustav and Van Gool, Luc},
  journal={arXiv preprint arXiv:2606.29020},
  year={2026}
}

@article{gao2026vefx,
  title={VEFX-Bench: A Holistic Benchmark for Generic Video Editing and Visual Effects},
  author={Gao, Xiangbo and Jiang, Sicong and Liu, Bangya and Chen, Xinghao and Yang, Minglai and Yang, Siyuan and Wu, Mingyang and Yu, Jiongze and Zheng, Qi and Wang, Haozhi and others},
  journal={arXiv preprint arXiv:2604.16272},
  year={2026}
}

@article{bian2025relightmaster,
  title={Relightmaster: Precise video relighting with multi-plane light images},
  author={Bian, Weikang and Shi, Xiaoyu and Huang, Zhaoyang and Bai, Jianhong and Wang, Qinghe and Wang, Xintao and Wan, Pengfei and Gai, Kun and Li, Hongsheng},
  journal={arXiv preprint arXiv:2511.06271},
  year={2025}
}

@inproceedings{li2025five,
  title={Five-bench: A fine-grained video editing benchmark for evaluating emerging diffusion and rectified flow models},
  author={Li, Minghan and Xie, Chenxi and Wu, Yichen and Zhang, Lei and Wang, Mengyu},
  booktitle={2025 IEEE/CVF International Conference on Computer Vision (ICCV)},
  pages={16672--16681},
  year={2025},
  organization={IEEE}
}

@inproceedings{chen2026ivebench,
  title={Ivebench: Modern benchmark suite for instruction-guided video editing assessment},
  author={Chen, Yinan and Zhang, Jiangning and Hu, Teng and Zeng, Yuxiang and Xue, Zhucun and He, Qingdong and Wang, Chengjie and Liu, Yong and Hu, Xiaobin and Yan, Shuicheng},
  booktitle={International Conference on Learning Representations},
  volume={2026},
  pages={137363--137383},
  year={2026}
}

@inproceedings{liu2024grounding,
  title={Grounding dino: Marrying dino with grounded pre-training for open-set object detection},
  author={Liu, Shilong and Zeng, Zhaoyang and Ren, Tianhe and Li, Feng and Zhang, Hao and Yang, Jie and Jiang, Qing and Li, Chunyuan and Yang, Jianwei and Su, Hang and others},
  booktitle={European conference on computer vision},
  pages={38--55},
  year={2024},
  organization={Springer}
}

@inproceedings{ravi2025sam,
  title={Sam 2: Segment anything in images and videos},
  author={Ravi, Nikhila and Gabeur, Valentin and Hu, Yuan-Ting and Hu, Ronghang and Ryali, Chaitanya and Ma, Tengyu and Khedr, Haitham and R{\"a}dle, Roman and Rolland, Chloe and Gustafson, Laura and others},
  booktitle={International Conference on Learning Representations},
  volume={2025},
  pages={28085--28128},
  year={2025}
}

@article{wan2025wan,
  title={Wan: Open and advanced large-scale video generative models},
  author={Wan, Team and Wang, Ang and Ai, Baole and Wen, Bin and Mao, Chaojie and Xie, Chen-Wei and Chen, Di and Yu, Feiwu and Zhao, Haiming and Yang, Jianxiao and others},
  journal={arXiv preprint arXiv:2503.20314},
  year={2025}
}

@article{cao2026mlv,
  title={MLV-Edit: Towards Consistent and Highly Efficient Editing for Minute-Level Videos},
  author={Cao, Yangyi and Li, Yuanhang and Chen, Lan and Mao, Qi},
  journal={arXiv preprint arXiv:2602.02123},
  year={2026}
}

@inproceedings{chen2026flowanchor,
  title={FlowAnchor: Stabilizing the Editing Signal for Inversion-Free Video Editing},
  author={Chen, Ze and Chen, Lan and Li, Yuanhang and Mao, Qi},
  booktitle={Proceedings of the 34th ACM International Conference on Multimedia},
  pages={986--994},
  year={2026}
}

@article{li2025ic,
  title={Ic-effect: Precise and efficient video effects editing via in-context learning},
  author={Li, Yuanhang and Song, Yiren and Bai, Junzhe and Liang, Xinran and Yang, Hu and Jin, Libiao and Mao, Qi},
  journal={arXiv preprint arXiv:2512.15635},
  year={2025}
}
}

\clearpage
\appendix

\twocolumn[
\begin{center}
    {\Large\bfseries Appendix}
\end{center}
\vspace{0.5em}
]


In this appendix, we present additional implementation details and additional results as follows:
\begin{compactitem}
    \item In \secref{supp_ueedit}, we describe UE-Edit dataset construction and training data selection.

    \item In \secref{supp_seda_impl}, we present the implementation details of SEDA, including adapter training and inference.

    \item In \secref{supp_experiments}, we describe benchmarks, baseline methods, and evaluation protocols.

    \item In \secref{supp_qualitative}, we provide additional qualitative comparisons for general and specialized editing tasks.
\end{compactitem}


\section{Additional Details of UE-Edit}
\label{sec:supp_ueedit}

\subsection{Scene and Asset Selection}
\label{sec:supp_scene}

\begin{figure}[t]
\centering
\includegraphics[width=1\linewidth]{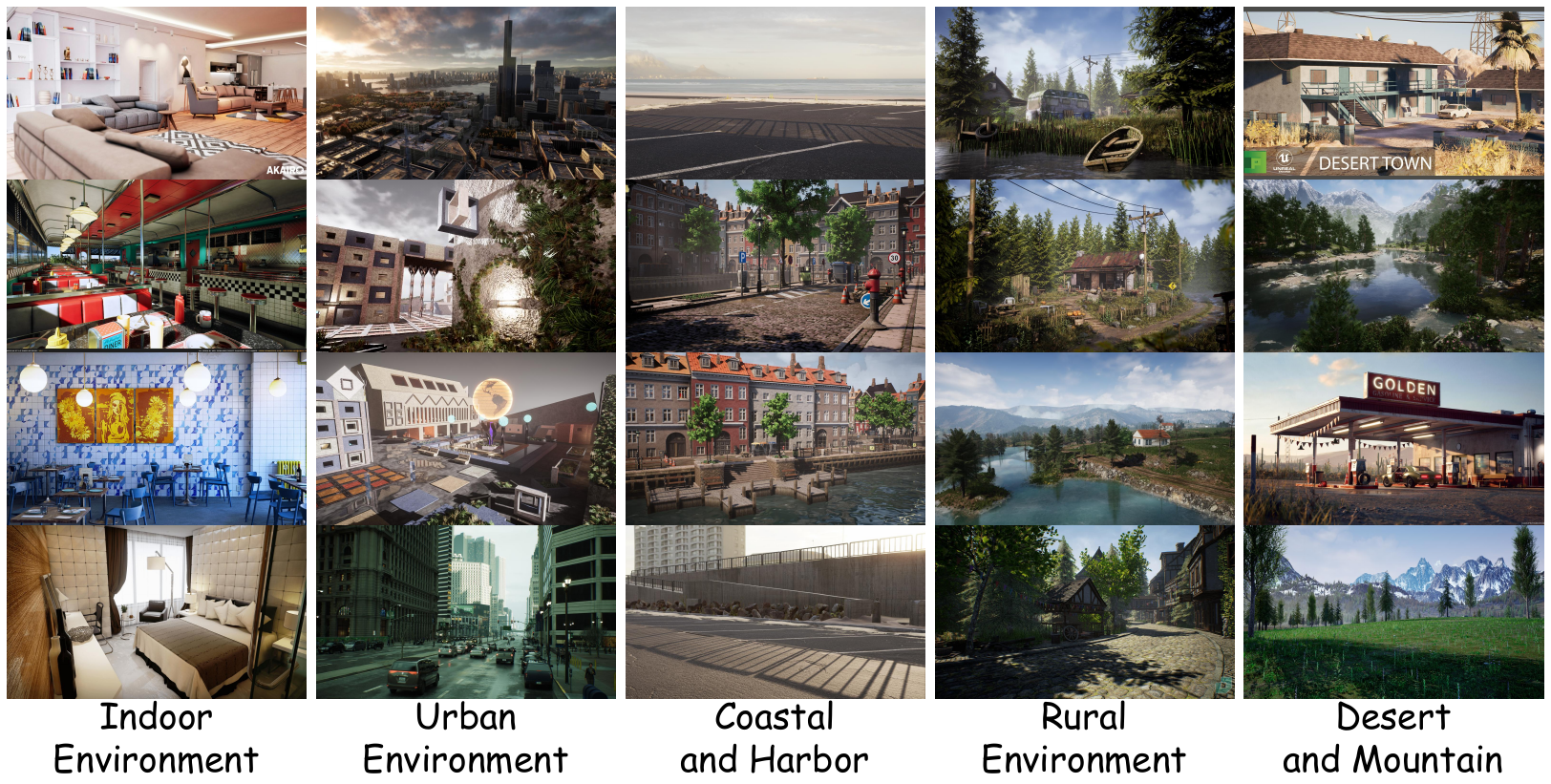}
\caption{\textbf{Representative UE scenes.} Examples include Bright Interior, CitySample, Nordic Harbour, Rural Cabins, and DesertTown, covering  diverse indoor and outdoor environments.}
\label{fig:scenes}
\vspace{-3 mm}
\end{figure}

As shown in \figref{scenes}, we manually select UE environments covering diverse indoor and outdoor settings:
\begin{compactitem}
\item \textbf{Indoor environments:} Bright Interior provides furnished indoor spaces for appearance  variations.
\item \textbf{Urban environments:} CitySample and Utopian City cover city streets and built-up areas, supporting variations in characters, actions, lighting, and weather.
\item \textbf{Coastal and harbor environments:} Beach and Nordic Harbour provide diverse shoreline  settings.
\item \textbf{Rural environments:} Rural Cabins and countryside landscapes extend coverage to rural buildings and natural surroundings.
\item \textbf{Desert and mountainous environments:} DesertTown and Mountain provide arid settlements and rugged natural terrain, further broadening environmental and subject coverage.
\end{compactitem}
Beyond the 41 selected UE scenes, the asset pool also covers a wide range of human characters, animals, vehicles, furniture, and everyday objects. Representative examples include pedestrians and vehicles from CitySample, character models from KPOP Ryu, animals from Animal Pack Ultra 2, and furniture and props from HQ Furniture Pack and Pantry Stuffers Pack One, among many others. The animation library further provides diverse motions, including walking and running for humans and animals, human dancing, and bird flight. 



\subsection{Quality Control and Pair Validation}
\label{sec:supp_quality_instruction}

\Paragraph{Recording integrity.}
Reliable pair construction requires complete recordings that conform to the prescribed temporal and spatial specifications. We check file availability, decoding success, frame count, frame rate, and resolution against the corresponding recording specifications using  automated scripts. Recordings with missing or corrupted frames, incomplete capture, or unavailable required sampling frames are excluded.

\begin{figure}[t]
    \centering
    \includegraphics[width=1\linewidth]{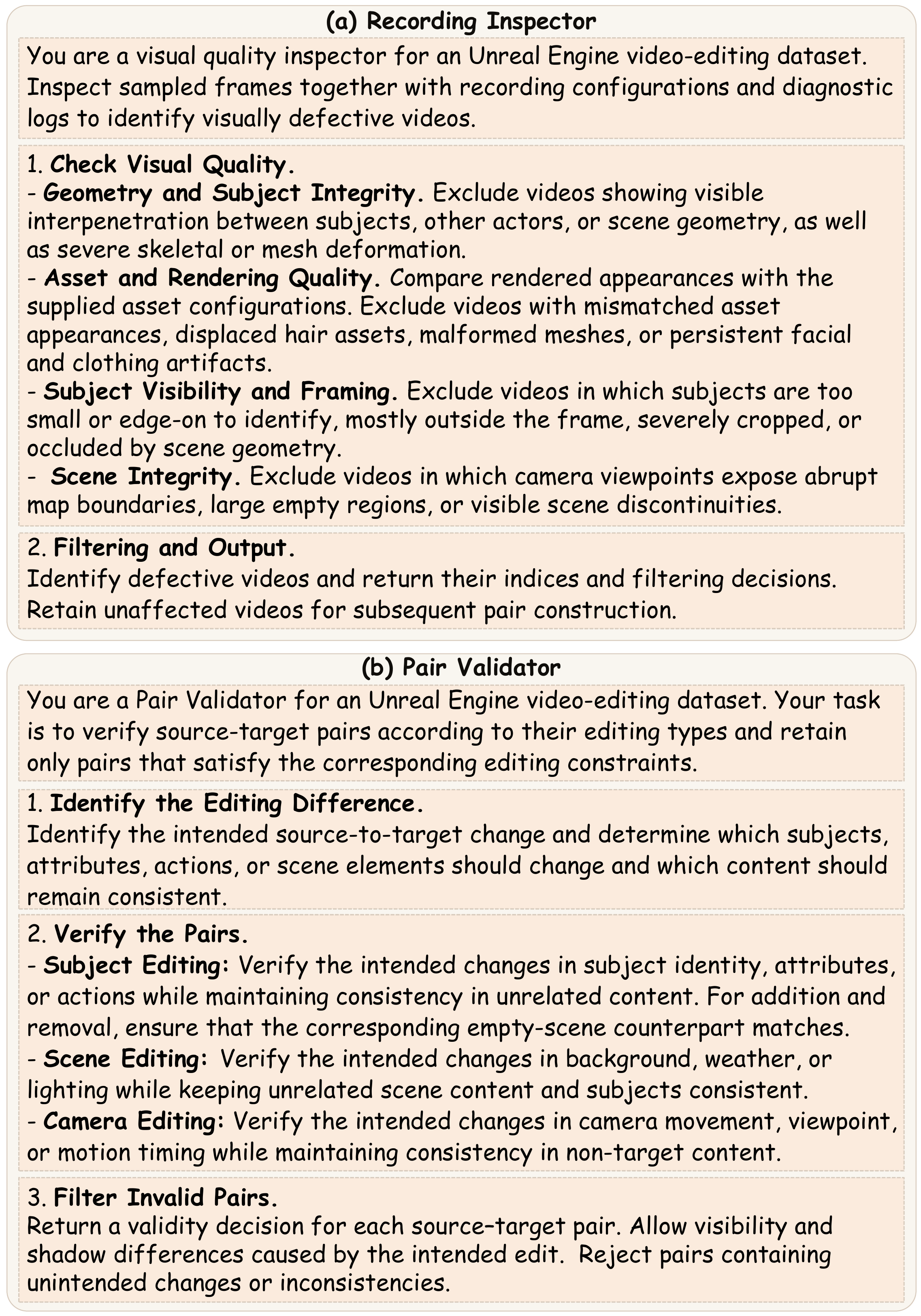}
    \caption{
    \textbf{VLM prompts for UE-Edit dataset construction.}
    (a) Recording Inspector filters visually defective recordings.
    (b) Pair Validator verifies source--target pair consistency.
    }
    \label{fig:supp-dataset}
\end{figure}

\Paragraph{Visual quality.}
Meeting the recording specifications alone does not guarantee visually reliable data, as rendering defects and composition issues can still compromise editing quality. We further employ GPT-6.1 as a vision-language model (VLM) for visual-quality assessment. For each recording, it acts as a Recording Inspector, taking sampled frames, recording configurations, and diagnostic logs as input. The inspection covers four aspects: geometry and subject integrity, asset and rendering quality, subject visibility and framing, and scene integrity. The corresponding inspection criteria and filtering instructions are provided in \figref{supp-dataset} (a). Videos with visual defects are excluded, while the remaining are retained for subsequent pair construction.

\Paragraph{Pair validity.}
A valid editing pair should isolate the intended editing operation while preserving unrelated content. We first compare recorded configurations to verify that non-target parameters remain unchanged. Following visual-quality filtering, GPT-6.1 acts as a Pair Validator, assessing each source--target pair according to its editing type using the prompt in \figref{supp-dataset} (b). It verifies whether the intended edit is correctly reflected and non-target content remains consistent, following the task-specific criteria shown in the figure. Several operation-specific constraints require additional attention: intended temporal changes, such as bullet time, are treated as part of the target edit. Subject-edit pairs are also checked for action compatibility, since identical action labels across assets may correspond to different poses or animation phases. Visibility and shadow differences caused by the intended edit are allowed, whereas unrelated scene changes and inconsistencies lead to rejection.

\begin{figure}[t]
    \centering
    \includegraphics[width=1\linewidth]{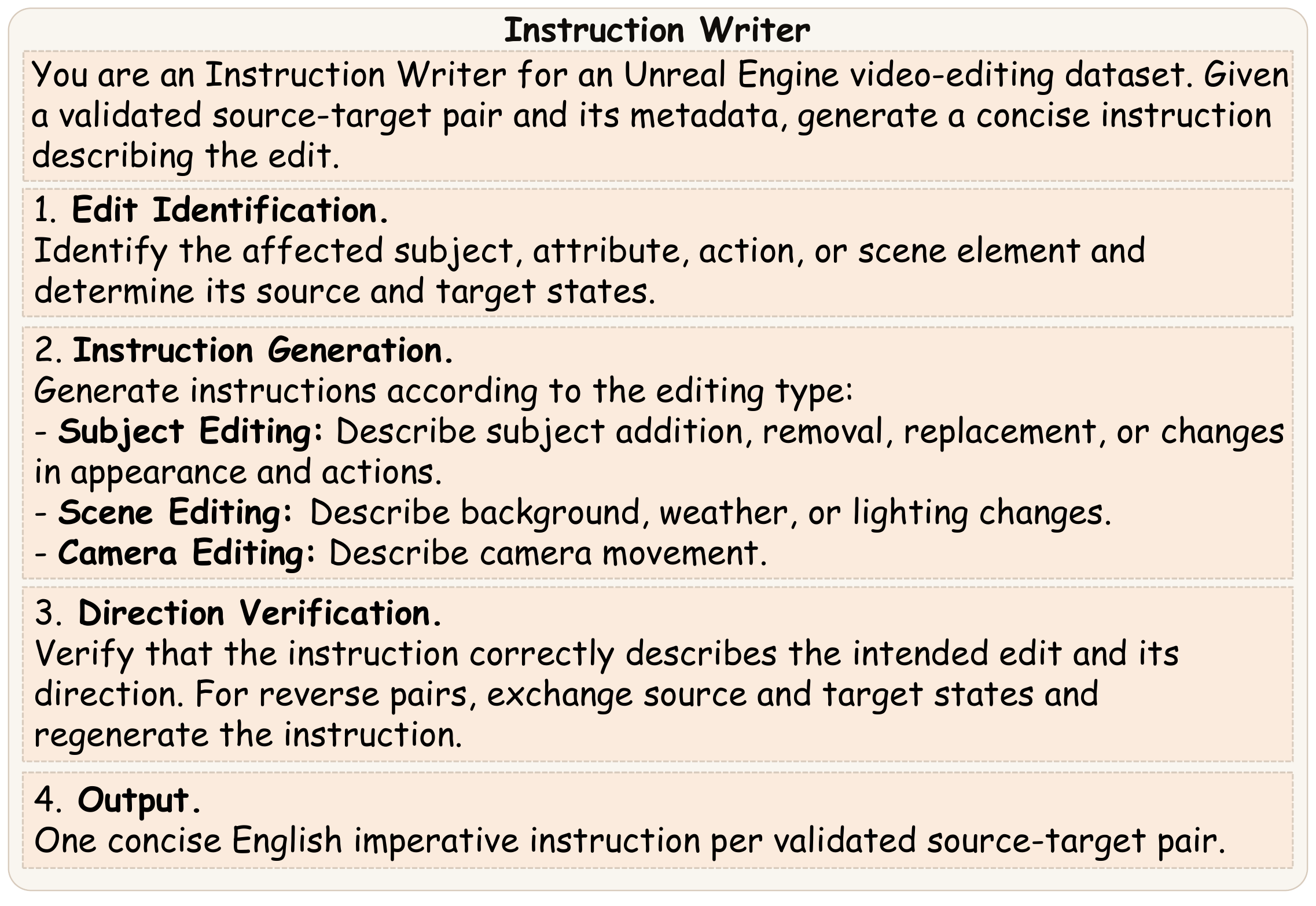}
    \caption{
    \textbf{VLM prompts for Instruction Generation.}
    Instruction Writer generates concise editing instructions
    for validated pairs.
    }
    \label{fig:supp-ins}
\end{figure}

\subsection{Instruction Generation}
\label{sec:supp_pairing}

\begin{figure*}[t]
    \centering
    \includegraphics[width=\textwidth]{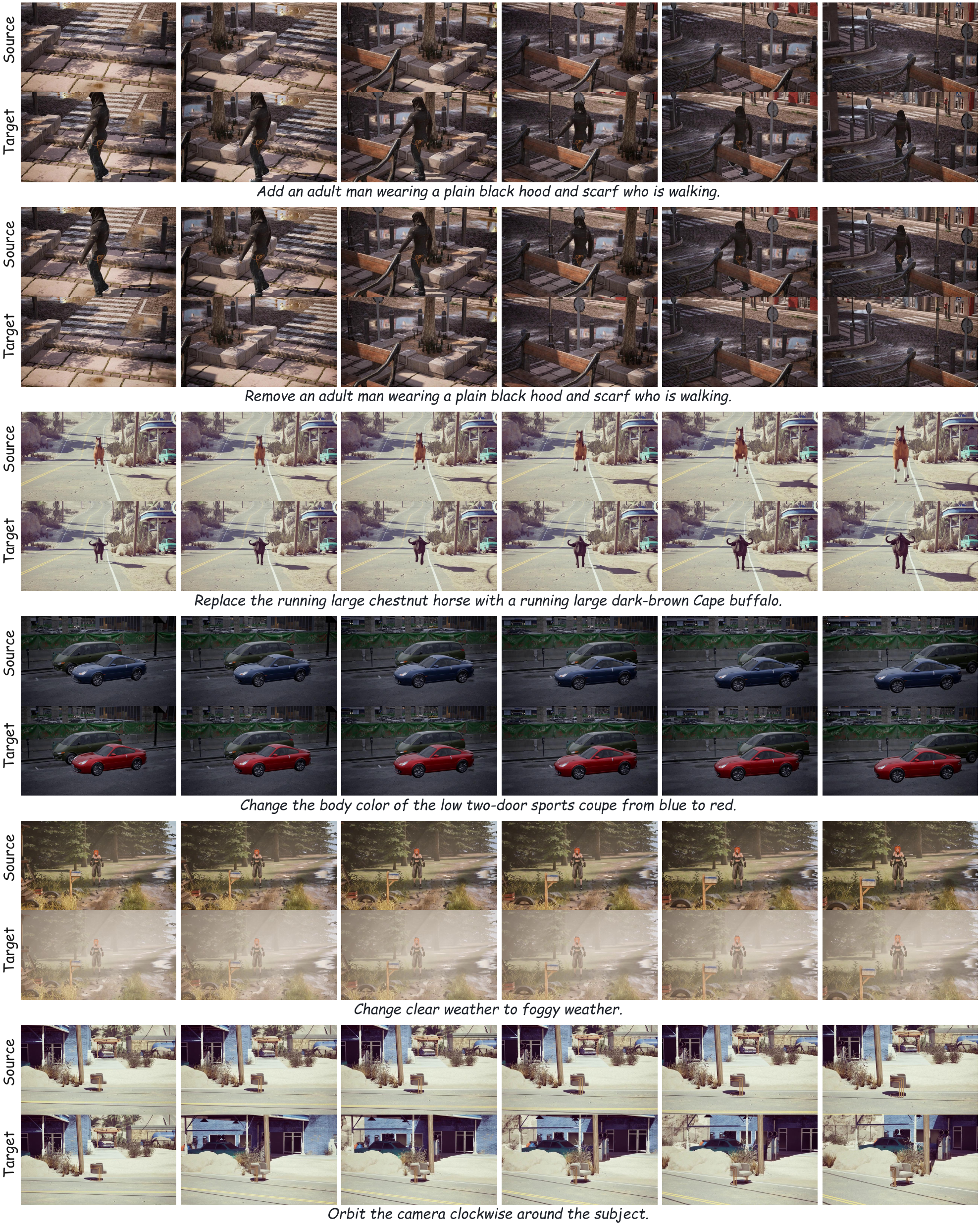}
    \caption{
    \textbf{Representative examples of instruction generation.}
    Each example shows sampled frames from the source video (upper row) and the corresponding target video (lower row), together with the generated editing instruction.
    }
    \label{fig:suppl-instruction}
\end{figure*}

For each validated directed source--target pair, we use GPT-6.1 as an Instruction Writer. Given the source--target pair and its associated metadata, the model generates one concise instruction according to the prompt in \figref{supp-ins}, which specifies edit identification, operation-specific instruction generation, and direction verification. Representative generated instructions are shown in Fig.~\ref{fig:suppl-instruction}.
To provide accurate and identifiable descriptions, asset identifiers, material slots, animation labels, and environment presets are mapped to text using semantic mappings and visual evidence.  Subject descriptions include only visible details necessary to identify the affected entity or specify the intended change.
The instruction generation follows the following rules:
\begin{compactitem}
    \item \textbf{Addition and removal.} Instructions use ``Add'' or ``Remove'', followed by a description of the target or source subject, respectively. Descriptions include distinguishing visual attributes, such as clothing, color, shape, or vehicle type, and actions or positions when necessary for identification.

    \item \textbf{Subject replacement.} Instructions follow ``Replace [source subject] with [target subject]'', using descriptions from both sides to identify the original and replacement subjects. Distinguishing attributes are included when necessary.

    \item \textbf{Appearance and attribute modification.} Instructions identify the affected subject or component and describe its transition using ``Change [attribute] from [source value] to [target value].'' This covers changes in appearance, clothing, equipment, color, material, shape, physical state, and accessory placement. Component descriptions are based on visible appearances rather than internal asset labels.

    \item \textbf{Scene editing.} Background replacement instructions describe the source and target settings using recognizable scene features. Weather, environmental effects, and lighting changes specify the corresponding state transitions. Time-of-day changes are distinguished from weather changes.

    \item \textbf{Camera motion.} The instructions describe the camera transformation, including motion type and direction. Orbit instructions specify the rotation direction and anchor, while bullet-time instructions describe the transition between normal motion and bullet time.
\end{compactitem}
Finally, GPT-6.1 verifies that each instruction correctly reflects the source–target difference, including the editing operation, subject reference, direction, and visual change.



\subsection{Editing Taxonomy}
\label{sec:supp_taxonomy}

UE-Edit contains 410,445 directed source--instruction--target triplets across 42 fine-grained editing types, organized into three categories.
\begin{compactitem}
    \item \textbf{Subject Editing.} The 23 types comprise subject addition, removal, and replacement; appearance and attribute modifications, including hairstyle, hair color, clothing, skin tone, armor, vehicle color, materials, surface design, object shape, and accessories; and subject action and motion changes. These tasks account for 389,745 directed triplets.
    \item \textbf{Scene Editing.} The 12 types cover background replacement and environmental changes, including fire, fog, falling leaves, rain, snow, clear weather, and restoration to the original environment, as well as time-of-day and lighting changes, including dusk, night, daylight, and original lighting. These tasks account for 12,678 directed triplets.
    \item \textbf{Camera Editing.} The 7 types cover dolly zoom, clockwise and counterclockwise camera orbits, bullet-time and normal-motion transitions, fixed camera viewpoints, and viewpoint conversions. These tasks account for 8,022 directed triplets.
\end{compactitem}
All counts are reported per directed triplet, with a valid forward pair and its semantically valid reverse counted separately.
Although UE-Edit contains 410K samples, training on the entire dataset would require substantially more computation and time, exceeding our available GPU budget. We therefore select balanced subsets to ensure sufficient task coverage and diverse supervision while keeping training costs manageable.
Specifically, the 64K general-editing subset covers four subject-level operations: addition, removal, replacement, and appearance modification. It includes people, animals, vehicles, and objects, with modifications primarily targeting visual attributes such as color and clothing. For specialized editing, we select 8K pairs each for camera and environmental editing. The latter covers weather, atmospheric effects, and time-of-day and lighting changes, excluding background-replacement pairs to ensure high-quality environmental-editing results.

\section{Model Implementation Details}
\label{sec:supp_seda_impl}

\subsection{Training}
\label{sec:Training}

\Paragraph{Scene Appearance Adapter (SAA).}
We train SAA using videos rendered from UE scenes. For each UE video, we use  GPT-6.1 to generate a corresponding text description by jointly considering its visual content and associated metadata. In each DiT block, SAA LoRA branches are inserted into the attention query, key, value, and output projections, as well as the two FFN linear projections. These branches operate exclusively on target-side tokens in the target denoising pathway. Only SAA parameters are optimized, while the pretrained DiT backbone, VAE, and text encoder remain frozen. Each SAA is trained for 5,000 steps on approximately 2,000 clips from its corresponding UE scene, with a LoRA rank of 64. This training produces 41 scene-specific SAA checkpoints.

\Paragraph{Cross-Scene Editing Adapter (CEA).}
CEA introduces trainable low-rank residuals into the query, key, and value of source-video tokens in video self-attention. The pretrained DiT remains frozen. 
For tokenization, the noisy target latent is embedded using the target patch projection, whereas the clean source latent is embedded using a separate conditioning patch projection, initialized by copying the target projection weights and kept frozen. The resulting source and target tokens are concatenated, with the instruction embedding injected separately through text cross-attention.
Training follows the target-side flow-matching objective, with the scheduler-weighted velocity loss defined in Eqs.~(4) and (5) of the main paper.
Inspired by the task-specific designs in KIWI-Edit~\cite{kiwiedit2026} and Ditto~\cite{ditto2026}, we train separate CEAs to accommodate the distinct objectives of general, camera, and environmental editing. 
The general CEA is trained on 64K pairs for 8,000 steps, while the camera and environmental CEAs are each trained on 8K pairs for 2,000 steps. For each task, training pairs are divided into scene-specific subsets, each associated with its corresponding frozen SAA. We adopt rolling training by switching the active scene subset and its corresponding SAA every 50 steps, while sharing the same CEA.

\Paragraph{Real-World Adapter (RA).}
We separately train a real-world adapter on 2,000 clips in total sampled from RealCam-Vid~\cite{zheng2025realcam} and DL3DV~\cite{ling2024dl3dv}, together with their corresponding text descriptions, for 5,000 steps with a LoRA rank of 64, providing real-world adaptation for inference.

\subsection{Inference}
\label{sec:supp_inference}

During inference, we load the pretrained Wan2.2-TI2V-5B backbone, the corresponding task-specific CEA, and the real-world adapter. Specifically, we select the general, camera, or environmental CEA according to the editing task. The real-world adapter replaces the UE-specific SAA used during training, providing real-world appearance adaptation. We use UniPC with 50 sampling steps, a flow shift of 5, a CFG scale of 5.0, and an RA scale of 1.0.

\subsection{Ablation Configurations}
\label{sec:supp_ablation}

We conduct two groups of ablations to investigate the roles of scene appearance modeling during training and real-world adaptation during inference, respectively.

\Paragraph{SAA ablations.}\\
To assess the role of SAA in decoupling scene appearance modeling from editing learning, we compare the full method with Fixed-Scene Editing Adapter (FEA) and w/o SAA. In the full method, we follow the complete training strategy described in \secref{Training}. For FEA, we use a single SAA trained on 2,000 clips pooled across all UE scenes for 5,000 steps, using the same training settings as the scene-specific SAAs. We keep it fixed throughout the editing training, without scene-wise switching. For w/o SAA, we train the editing model directly on UE paired data without SAA. Each configuration is trained independently for 8,000 steps using the same 64K training pairs and optimization settings. All three configurations are evaluated using the same RA-based inference setup. These comparisons assess the contribution of SAA-based appearance modeling.

\Paragraph{Real-world adaptation ablations.}\
To evaluate the effectiveness of RA, we use the general-editing CEA trained as the common starting point. For w/o RA, we directly evaluate this CEA without RA. For paired fine-tuning (PFT), we further fine-tune the same CEA for 500 steps on 2,000 paired editing samples derived from real-world videos in Ditto-1M~\cite{ditto2026}, using the corresponding editing instructions provided by the dataset and covering the four general-editing operations. Following the CEA training procedure, we directly update the pretrained CEA parameters using the paired editing objective while keeping the other CEA training settings unchanged, without activating either SAA or RA. At inference, w/o RA uses the original general-editing CEA, whereas PFT uses its fine-tuned version; neither variant loads the UE-specific SAA or the real-world adapter. In contrast, the full method uses the original CEA together with RA for inference. These comparisons examine whether RA provides more effective real-world appearance adaptation than directly applying the UE-trained CEA or fine-tuning it on paired real-world editing data.

\section{Baselines and Evaluation Protocol}
\label{sec:supp_experiments}

\subsection{Baseline Implementations}
\label{sec:supp_baselines}


We evaluate the baselines using their released pretrained checkpoints and recommended inference configurations.

\begin{compactitem}
    \item \textbf{General editing.}
    KIWI-Edit~\cite{kiwiedit2026} combines a multimodal large language model (MLLM) with a video diffusion transformer (DiT). We use its instruction-only checkpoint for editing.
    Lucy-Edit~\cite{decart2025lucyedit} performs in-context editing by concatenating source-video latents with noisy target latents and applying text-conditioned rectified-flow denoising.
    DiTTo~\cite{ditto2026} employs a distilled video editing model with a temporal enhancer. We use its ditto-local checkpoint for inference. ReCo~\cite{zhang2025region} adopts joint source--target denoising with regional latent and attention regularization to constrain edits and reduce unintended changes to non-editing regions.

    \item \textbf{Camera editing.}
    ReCamMaster~\cite{bai2025recammaster} conditions a pretrained video diffusion model on the source video and target camera poses. TrajectoryCrafter~\cite{yu2025trajectorycrafter} reconstructs a dynamic point cloud from estimated depth, renders novel views along the target trajectory, and synthesizes the video using the diffusion model.

    \item \textbf{Environment editing.}
    RelightVid~\cite{fang2025relightvid} introduces temporal layers into a pretrained relighting diffusion model and is used for time-of-day editing. WeatherCrafter~\cite{qian2026semantic} combines  appearance guidance, physics-informed weather-particle dynamics, and geometry-aware conditioning for weather synthesis.
\end{compactitem}

\begin{table}[t]
\centering
\caption{\textbf{Task-specific VLM evaluation on environmental editing.}
Results for weather editing (top) and time-of-day and lighting changes (bottom).}
\label{tab:env_subsets}
\setlength{\tabcolsep}{5pt}
\small
\begin{tabular}{lcccc}
\toprule
Method & IF$\uparrow$ & RQ$\uparrow$ & EE$\uparrow$ & GeoAgg$\uparrow$ \\
\midrule
WeatherCrafter~\cite{qian2026semantic} & 1.106 & 3.069 & 3.259 & 2.127 \\
Ours & \textbf{3.151} & \textbf{3.518} & \textbf{3.422} & \textbf{3.169} \\
\midrule
RelightVid~\cite{fang2025relightvid} & 1.955 & 2.676 & 2.479 & 1.456 \\
Ours & \textbf{2.877} & \textbf{3.526} & \textbf{3.172} & \textbf{2.943} \\
\bottomrule
\end{tabular}
\end{table}

\subsection{Evaluation Protocol}
\label{sec:supp_eval_protocol}
For general editing, we evaluate our method using the general-editing CEA alongside all general-editing baselines on the same 263 cases. For specialized editing, the benchmark contains 294 cases, including 146 camera-editing cases and 148 environmental-editing cases. The environmental subset consists of 74 weather-editing cases and 74 time-of-day and lighting cases. We use the corresponding camera-editing and environmental-editing CEAs for these tasks. ReCamMaster~\cite{bai2025recammaster} and TrajectoryCrafter~\cite{yu2025trajectorycrafter} are evaluated on the same 146 camera-editing cases using their respective original camera-control and inference pipelines. For environmental editing, WeatherCrafter~\cite{qian2026semantic} is evaluated on the 74 weather-editing cases, while RelightVid~\cite{fang2025relightvid} is evaluated on the 74 time-of-day and lighting cases. We additionally report UE-Edit's results on these two task-specific subsets in Table~\ref{tab:env_subsets} for direct comparison with the corresponding baselines.

To accommodate the different evaluation requirements, we use both automatic metrics and the VLM-based evaluator  VEFX-Reward-32B~\cite{gao2026vefx} for general editing, while relying only on VEFX for specialized editing. Since camera and environmental edits involve video-wide transformations, conventional automatic metrics may penalize intended changes or fail to jointly capture instruction execution, visual quality, temporal consistency, and non-target content preservation. We therefore adopt VEFX to comprehensively assess these aspects under a consistent protocol across all methods.

\subsection{Automatic Metrics}
\label{sec:supp_metrics}

We provide implementation details for the automatic metrics in the following categories:
\begin{compactitem}
    \item \textbf{Text alignment.}
    CLIP-T uses CLIP ViT-L/14 to compute cosine similarity between unit-normalized projected image and text embeddings, scaled by CLIP's learned logit multiplier. The similarity score is obtained by averaging the frame-wise similarities across all frames.
    
    \item \textbf{Temporal consistency.}
    CLIP-F uses pooled visual features from CLIP ViT-L/14. We compute the nonnegative cosine similarity between adjacent unit-normalized frame features and average the scores over all decoded output frames.

    \item \textbf{Content preservation.}
    Full-frame LPIPS and PSNR are computed between the edited output and the original source video to diagnose source-content preservation. The LPIPS uses the AlexNet backbone with RGB inputs normalized to $[-1,1]$, while PSNR is computed on 8-bit RGB values.
    For background metrics, GroundingDINO~\cite{liu2024grounding} localizes the source edit region using instruction-derived queries, and SAM~2~\cite{ravi2025sam} propagates the masks across frames. Background metrics are computed on the complement of these source-derived masks, which are shared across all methods. Addition cases are excluded from background metrics because the added subjects have no corresponding regions in the source videos from which to derive edit masks.
    We first average valid frame-level scores within each video and then compute an equally weighted average across videos.
\end{compactitem}

\subsection{VLM Evaluation}
\label{sec:supp_vlm}
We use VEFX-Reward-32B~\cite{gao2026vefx}, based on Qwen3-VL-32B-Instruct, for both general and specialized editing. Each evaluation takes the original source video, the edited output, and the exact editing instruction from the corresponding test sample. It requests independent scores from 1 to 4 for three dimensions:
\begin{compactitem}
    \item \textbf{Instruction Following (IF).} Evaluates whether the requested edit is correctly and completely executed. 
    \item \textbf{Render Quality (RQ).} Evaluates visual clarity, naturalness, physical plausibility, and temporal consistency.
    \item \textbf{Edit Exclusivity (EE).} Evaluates unintended changes to non-target content, including backgrounds, unrelated objects, and subject identities.
\end{compactitem}
The three dimensions are scored independently: an unchanged output receives the lowest IF score, but its RQ is assessed separately. Requested global appearance or camera changes are not treated as unintended edits.

Following the released implementation, both videos are uniformly sampled at 4 fps using aligned temporal indices, with a maximum of $399,360$ pixels per frame. The three dimensions are queried using separate reward tokens and a shared ordinal-regression head. Although the prompt specifies four ordinal levels, the model converts the predicted threshold probabilities into continuous scores in $[1,4]$.

For video $i$, let $s_{d,i}\in[1,4]$ denote the predicted score for dimension $d$, and let $x_{d,i}=(s_{d,i}-1)/3$ be its normalized value. Following the VEFX-Bench GeoAgg protocol, IF receives twice the weight of RQ and EE:
\begin{equation}
g_i=1+3\left(
x_{\mathrm{IF},i}^{2}
\cdot x_{\mathrm{RQ},i}
\cdot x_{\mathrm{EE},i}
\right)^{1/4}.
\label{eq:supp_geoagg}
\end{equation}
We compute GeoAgg for each video and average the scores over cases with all three ratings.






\section{Qualitative Evaluation Details}
\label{sec:supp_qualitative}

\subsection{General Editing}
\label{sec:supp_general_visual}

\begin{figure*}[t]
    \centering
    \includegraphics[width=\textwidth]{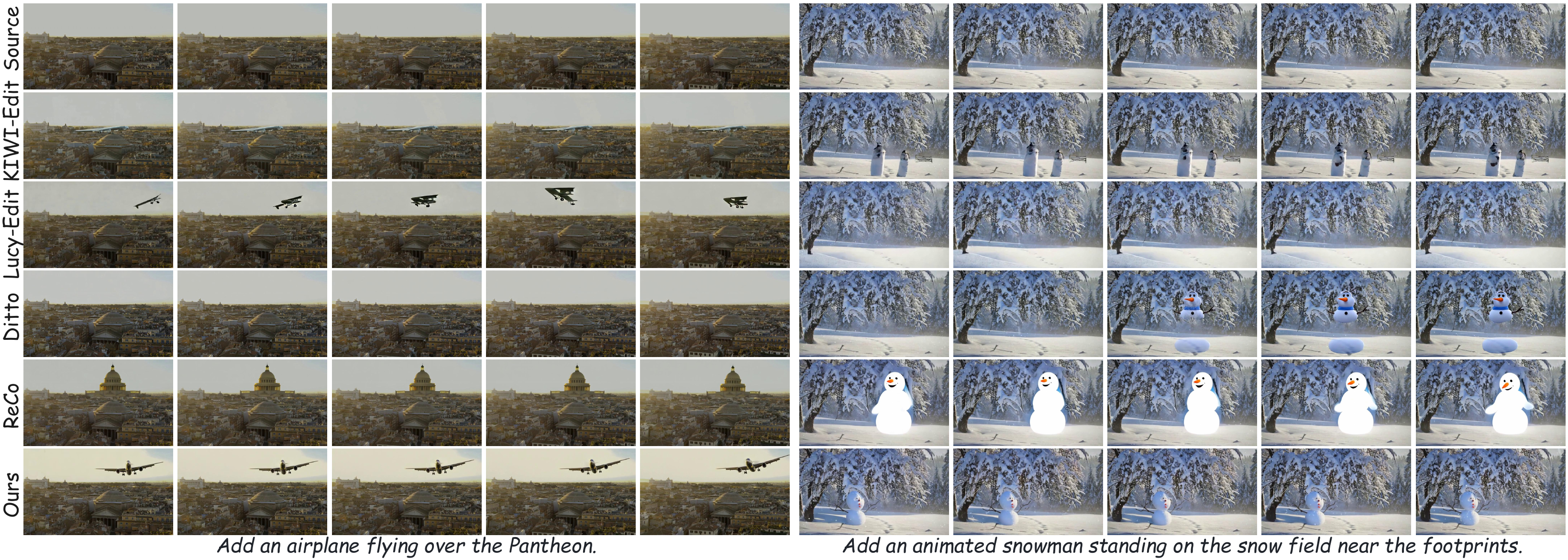}
    \caption{
    \textbf{Additional object addition results.}
    UE-Edit adds an airplane (left) and an animated snowman (right).
    }
    \label{fig:suppl-add}
\end{figure*}

\begin{figure*}[t]
    \centering
    \includegraphics[width=\textwidth]{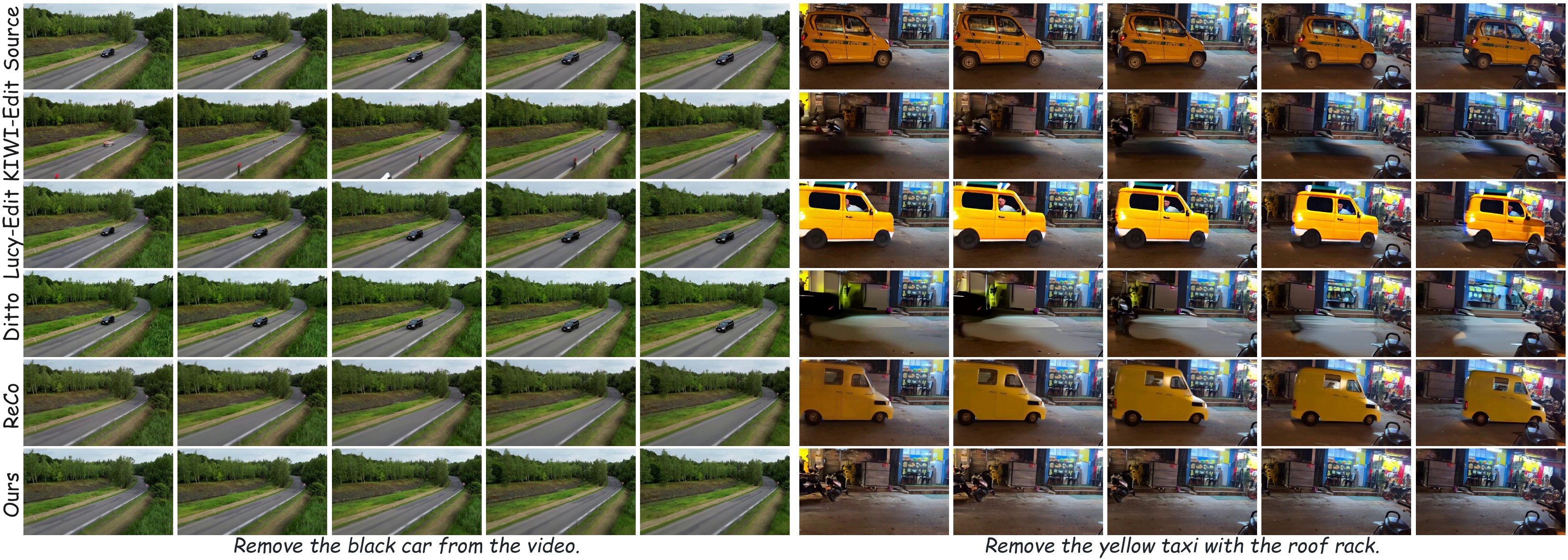}
    \caption{
    \textbf{Additional object removal results.}
    UE-Edit removes a black car (left) and a yellow taxi (right).
    }
    \label{fig:suppl-delete}
\end{figure*}

\begin{figure*}[t]
    \centering
    \includegraphics[width=\textwidth]{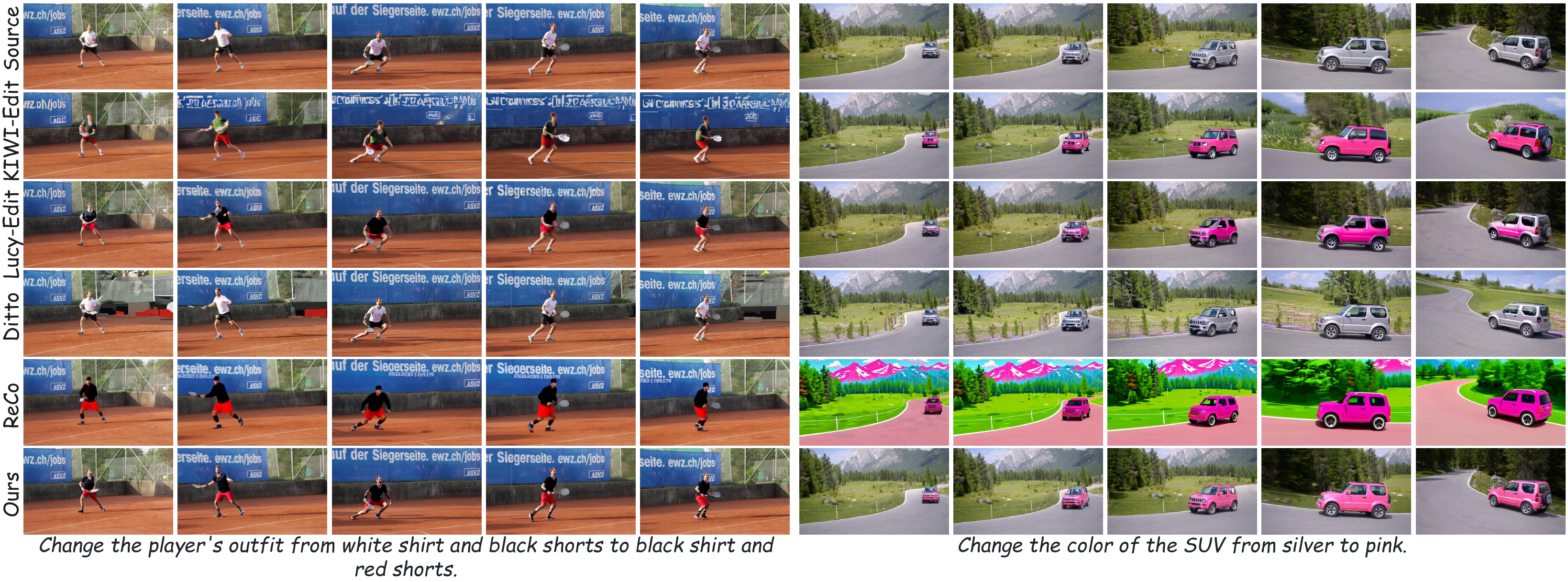}
    \caption{
    \textbf{Additional attribute modification results.}
    UE-Edit changes a tennis player's outfit (left), and recolors a silver SUV pink (right).
    }
    \label{fig:suppl-modify}
\end{figure*}

\begin{figure*}[t]
    \centering
    \includegraphics[width=\textwidth]{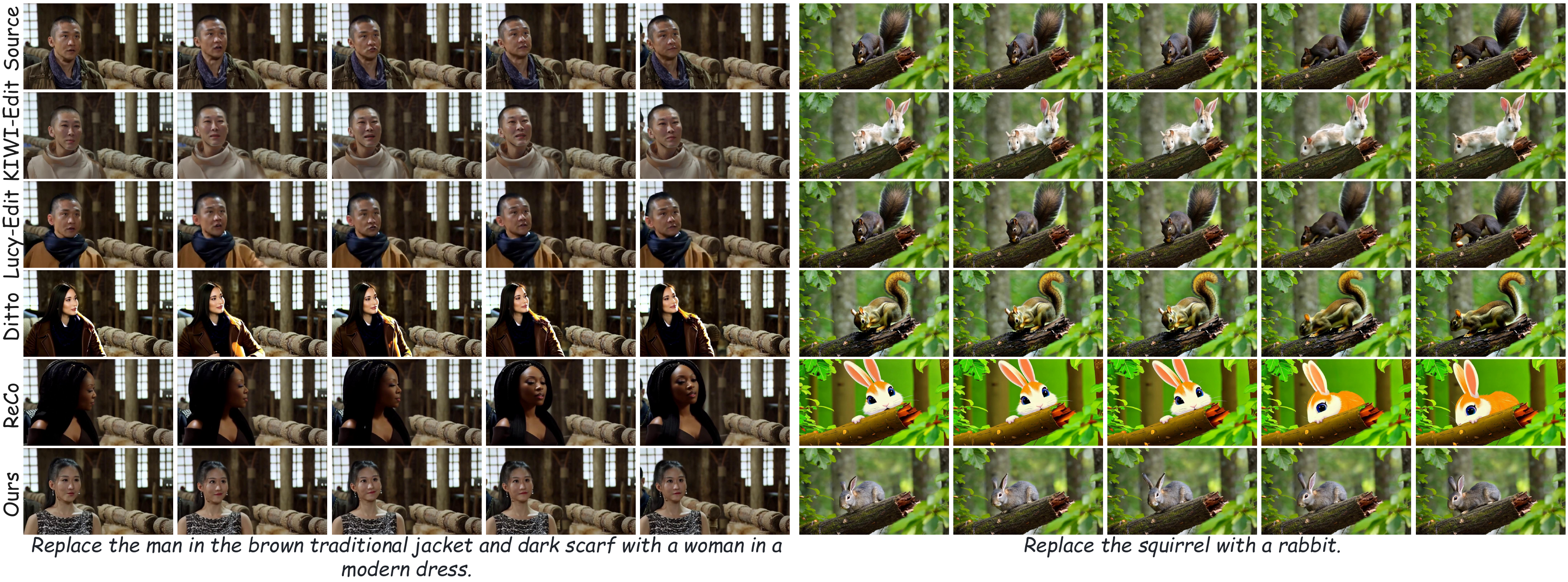}
    \vspace{-6mm}
    \caption{
    \textbf{Additional subject replacement results.}
    UE-Edit replaces a man with a woman (left), and a squirrel with a rabbit (right).
    }
    \label{fig:suppl-replace}
\end{figure*}

The additional comparisons in Figs.~\ref{fig:suppl-add}--\ref{fig:suppl-replace} demonstrate the effectiveness of UE-Edit across diverse object-level editing tasks. UE-Edit achieves accurate and complete edits while maintaining subject consistency, temporal coherence, and surrounding scene content. In contrast, competing methods often suffer from incomplete editing, leaving original objects or attributes unchanged, inaccurate subject replacements, and unintended modifications to unrelated regions. These results highlight the ability of UE-Edit to perform precise semantic changes with minimal disturbance to the original video.

\subsection{Camera and Environment Editing}
\label{sec:supp_special_visual}

\begin{figure*}[t]
    \centering
    \includegraphics[width=\textwidth]{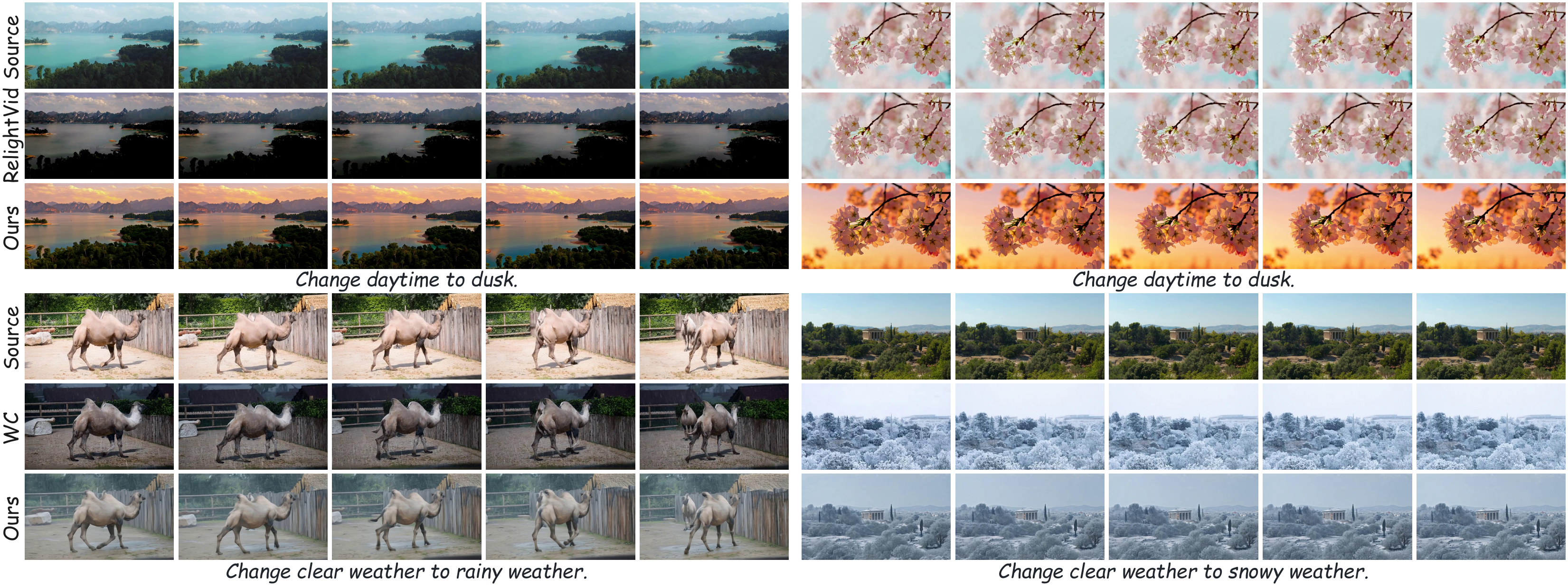}
    \vspace{-6mm}
    \caption{
    \textbf{Additional environmental editing results.} WC denotes WeatherCrafter~\cite{qian2026semantic}.
    }
    \label{fig:suppl-bg}
\end{figure*}

\begin{figure*}[t]
    \centering
    \includegraphics[width=\textwidth]{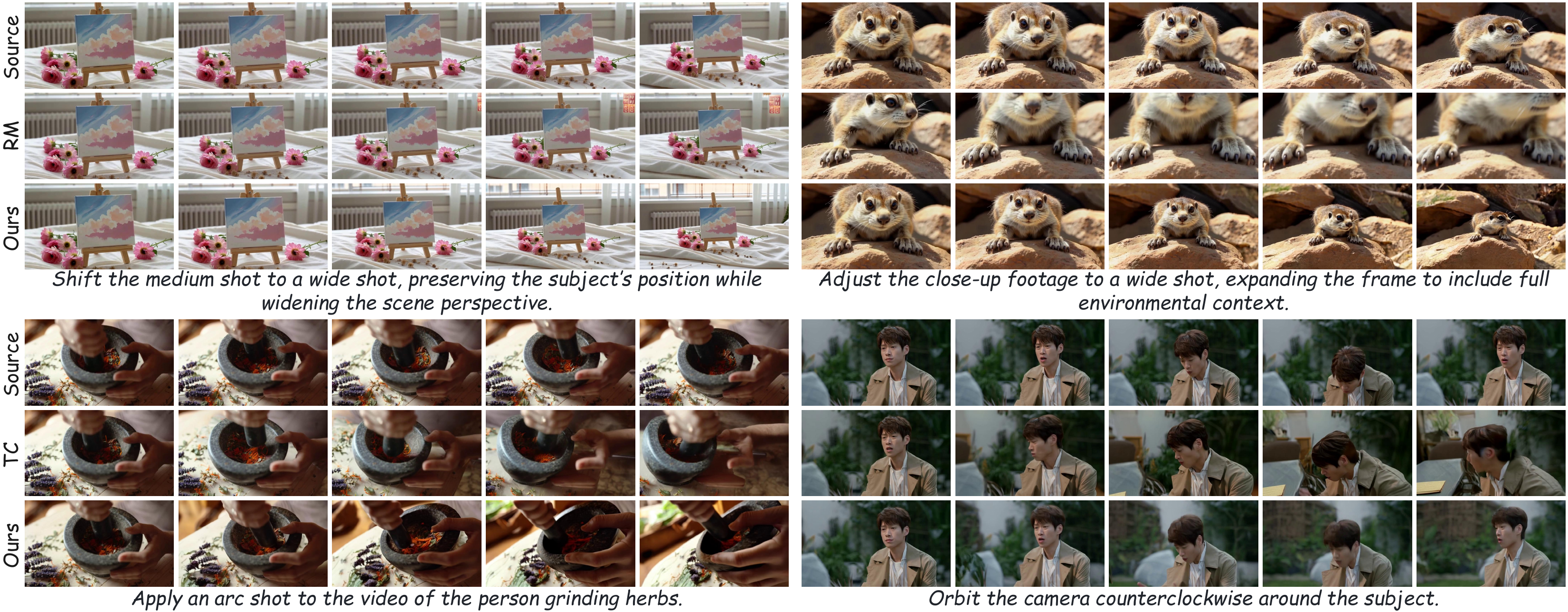}
    \vspace{-6mm}
    \caption{
    \textbf{Additional camera editing results.} RM and TC denote ReCamMaster~\cite{bai2025recammaster} and TrajectoryCrafter~\cite{yu2025trajectorycrafter}, respectively.
    }
    \label{fig:suppl-camera}
\end{figure*}

The additional comparisons in Figs.~\ref{fig:suppl-bg} and~\ref{fig:suppl-camera} demonstrate the effectiveness of UE-Edit in camera and environmental editing. UE-Edit achieves accurate camera transformations and natural environmental changes while maintaining temporal coherence, consistent scene composition, and visual quality. In contrast, competing methods often produce insufficient viewpoint changes, unnatural environmental effects, and degraded scene visibility. These results highlight the ability of UE-Edit to perform diverse camera and environmental transformations while maintaining visual consistency across frames.


\end{document}